\documentclass[11pt]{article}

\usepackage[utf8]{inputenc}
\usepackage[T1]{fontenc}
\usepackage{lmodern}
\usepackage[margin=1in]{geometry}
\usepackage{amsmath,amssymb,amsthm}
\usepackage{graphicx}
\usepackage{booktabs}
\usepackage{caption}
\usepackage{subcaption}
\usepackage{placeins}
\usepackage{xcolor}
\usepackage{microtype}
\usepackage{enumitem}
\usepackage[hidelinks,pdftitle={From Predicting to Deciding: A Causal--Agentic Framework for Conversational Intervention Analysis in Retail},pdfauthor={Sourish Dey}]{hyperref}
\usepackage{cleveref}
\usepackage[round,sort]{natbib}
\definecolor{navy}{HTML}{13243F}
\definecolor{teal}{HTML}{108C84}
\hypersetup{colorlinks=true, linkcolor=navy, citecolor=teal, urlcolor=teal}

\graphicspath{{figures/}}

\newtheorem{assumption}{Assumption}

\title{\textbf{From Predicting to Deciding:\\
A Causal--Agentic Framework for Conversational\\
Intervention Analysis in Retail}}

\author{
  Sourish Dey\\
  \href{https://orcid.org/0009-0002-3565-7304}{ORCID: 0009-0002-3565-7304}\\
  \textit{Machine Learning and Artificial Intelligence, SumUp}\\
  Corresponding author: \href{mailto:sourish.dey@sumup.com}{\texttt{sourish.dey@sumup.com}}\\
  \href{mailto:sourish.syntel@gmail.com}{\texttt{sourish.syntel@gmail.com}}
}
\date{June 29, 2026}

\begin{document}
\maketitle

\begin{abstract}
Large language model (LLM) agents are increasingly used as natural-language
interfaces to business data, yet the analytics they invoke are almost always
predictive, not interventional, and answering interventional questions from
historical correlations alone is unsafe. We present a framework that couples
causal inference with a conversational agent: an inference layer estimates
how an intervention's effect varies across contexts and turns that into a
confidence-qualified recommendation, while an agentic layer interprets the
question, calls the right analysis, and audits its own answers. Closely
related conversational causal and prescriptive agents already exist; what
this paper contributes on top of that integration pattern is an evaluation
and governance layer wrapped around it, tested here on a large public
retail panel. Two markdown levers each show a significant average effect
under the panel's primary, store-department-week specification, but the
department-level treatment is in fact an unidentified rescaling of a
store-week decision, and neither lever's effect survives further testing:
one fails a two-way fixed-effects check whose own validity is compromised
by repeated, heterogeneous treatment timing, the other lacks corroboration
from an independent backdoor estimator. We report this as a
specification-dependence finding, not a validated business result,
compounding heterogeneity that already makes any single average a poor
decision guide. Two further results extend beyond this system: an
evaluation methodology pairing causal refutation with golden-set, ablation,
and adversarial testing, reported with null results and bugs intact; and a
transferable finding that LLM-as-judge scores did not move when two real
tool-level bugs were present and later fixed. This is an applied
contribution built on established techniques, offered as a template for
moving from descriptive dashboards toward responsible, conversational
decision support.
\end{abstract}


% ===========================================================================
\section{Introduction}
% ===========================================================================
The dominant paradigm for applied machine learning in business is prediction:
given features, forecast an outcome. Yet the questions that actually drive
decisions are interventional. A merchandiser does not ask ``what will next
week's sales be?''; they ask ``if I increase markdown depth by $10\%$ in this
store, what happens to sales, and which combination of levers gets me to a
$+20\%$ target?'' These are questions about \emph{actions in a world that has not
yet happened}, and a model trained to recognise patterns in historical data has,
by construction, no notion of intervention~\citep{pearl2009,imbens2015}.

The gap is not merely philosophical. In observational retail data, promotional
levers are deployed precisely when managers expect them to help---around
holidays, seasonal peaks, and demand shocks. A naive correlational model
therefore credits the markdown with sales lift that was in fact driven by the
holiday, recommending the wrong lever or the right lever at the wrong magnitude.
Confounding is the rule, not the exception, and it is exactly what causal
inference is designed to neutralise.

At the same time, the interface to analytics is changing. LLM agents now let
users query data conversationally, but most such agents wrap \emph{predictive}
tools, inheriting the prediction--decision gap and adding a new failure mode:
the agent may answer fluently and confidently while silently misusing a tool or
fabricating a number. Trust therefore requires two things that are usually
treated separately---causally valid estimates, and runtime observability of the
agent that surfaces them.

\paragraph{What this paper adds.} Wiring causal inference behind a
conversational interface, so an interventional business question is
answered by an identified estimate rather than a correlational
pattern-match, is the integration this paper builds; it is not, on its
own, where the paper claims novelty. Closely related conversational
causal and prescriptive agents already exist---PrecAIse
\citep{orderique2024precaise}, Causal-Copilot \citep{wang2025causalcopilot},
and CausalAgent \citep{zhu2026causalagent}---and \cref{sec:related}
positions this system against each of them in detail. What this paper
\emph{tests}, which those three do not report, is where the contribution
is sharpest. Two results carry beyond this system.
First, an evaluation methodology that pairs causal-layer refutation with
agent-layer golden-set, ablation, and adversarial evaluation, reported with
null results and implementation bugs intact rather than suppressed
(\cref{sec:offline-eval,sec:ablations,sec:adversarial})---no comparator we
are aware of evaluates an agentic causal system this way, and it generalises
to any tool-using agent, not just this one. Second, a specific,
transferable, negative finding inside that evaluation: LLM-as-judge
groundedness scores did not move when two real tool-level implementation
bugs were present and later fixed (\cref{sec:adversarial})---evidence
that a widely used automated evaluation practice can be structurally blind
to the correctness failures that matter most, not just to this system's
bugs. We also add one baseline the agentic-versus-non-agentic question
turns on directly (\cref{sec:baseline}): a deterministic, regex- and
keyword-rule-based baseline with no LLM call anywhere in tool routing,
argument extraction, or answer synthesis, run on the same golden set,
rather than a head-to-head comparison against other agent orchestration
frameworks, which would not bear on the paper's causal-inference claim. The
DML causal
forest, DoWhy backdoor identification, the ReAct/LangGraph orchestration
pattern, and LLM-as-judge scoring are each established techniques used here
as published, not proposed here as new (\cref{sec:related}); readers
looking for a new estimator or orchestration algorithm will not find one,
and \cref{sec:limits} returns to what that scoping does and does not cover.

\paragraph{Contributions.} This paper makes the following contributions.
\begin{enumerate}[leftmargin=1.4em,itemsep=2pt]
  \item A \textbf{causal--agentic framework}, occupying the same integration
        space as recent conversational causal/prescriptive agents
        (\cref{sec:related}), that exposes heterogeneous-effect
        estimation, what-if simulation, and effect attribution as tools an LLM
        agent can invoke from natural language, with conversational state
        persistence across turns (\cref{sec:system}).
  \item A \textbf{dual-engine inference design} that pairs an EconML DML causal
        forest (for targeting and multi-lever optimisation) with a DoWhy
        causal-graph model (for identification and refutation), and a precise
        account of the estimands and orthogonality conditions each relies on
        (\cref{sec:theory}).
  \item An \textbf{LLM-observability layer} that audits tool usage in real time
        and scores faithfulness, context relevance, and answer relevance with an
        LLM-as-judge, requiring no changes at the agent call site
        (\cref{sec:obs}), evaluated both \textbf{online} on live traces
        (\cref{sec:online-obs}) and \textbf{offline} on a labelled $24$-question
        golden set, scored by a judge model deliberately different from the
        agent's own, with ground-truth tool labels (\cref{sec:offline-eval})---a
        code audit alongside that evaluation found and fixed two real tool-level
        bugs (a causal-estimate artefact that was never built, and a dependency
        regression that had silently broken a second tool), neither of which the
        fluent answers or high judge scores alone revealed. A ten-question
        adversarial slice further stress-tests the prompt-injection surface
        (\cref{sec:adversarial}), against which the agent's system prompt and a
        deterministic answer-verification guardrail achieve a mean injection
        resistance of $0.95$ with no measured cost to the golden set's
        benign-question performance.
  \item A \textbf{governance-and-guardrails analysis} (\cref{sec:governance})
        that separates epistemic risk from agentic-orchestration risk, audits
        which guardrails this system actually implements against its own
        source (action-space containment, a bounded orchestration loop,
        contained failure handling, graded confidence, an audit trail, and a
        structural human-in-the-loop gate), and lists the ones it does not,
        including a concrete unbounded-parameter gap found by reading the
        optimiser's own constraint code.
  \item An \textbf{empirical study} on a public $421{,}570$-row retail panel
        that we position as a stress test of the framework's audit
        machinery, not as a source of a validated business estimate: the
        panel records markdown at store--department--week grain, but the
        underlying managerial decision is made at store--week grain and the
        department-level figures are an unidentified rescaling of it
        (\cref{sec:results} states this where the treatment variable is
        built; \cref{sec:limits} works out the consequences in full), and a
        store-clustered two-way fixed-effects check and an independent OLS
        backdoor specification each invalidate a different one of the two
        managerial levers' average effects, with the fixed-effects check
        itself known to be a biased arbiter under this panel's
        repeated-treatment, heterogeneous-effect structure
        (\cref{sec:robustness,sec:causal-vs-corr})---so the study reports
        specification-dependence of the average effect itself as a finding
        rather than resolving it in favour of either lever, and asserts no
        validated headline effect size. Short of that headline caveat, the
        study still tests, rather than asserts, whether markdown effects are
        segment-structured, with a store-clustered bootstrap valid for this
        hypothesis rather than a test that treats fitted, mutually-dependent
        forest predictions as independent data: segment- and holiday-level
        point estimates are individually well-estimated, but their pairwise
        differences do not clear significance at this replicate count, a
        null result the naive version of this test would likely have missed
        (\cref{sec:hte-segments})---refutation behaviour consistent with
        valid identification,
        and honestly-reported overlap, trimmed-sample, and sensitivity
        diagnostics that qualify the headline estimates rather than only the
        results that look favourable
        (\cref{sec:results}).
  \item \textbf{Ablations} that test, rather than assert, two systems-layer
        design claims (\cref{sec:ablations}): a naive-vs-causal comparison
        showing a complete sign flip on a real driver, a $100\%$-vs-$37.5\%$
        gap when the LLM disambiguation tier is removed, and an honestly
        reported null result on the scope-memory tier, which we did not
        manage to break empirically at the conversation lengths tested.
\end{enumerate}

% ===========================================================================
\section{Related Work}
\label{sec:related}
% ===========================================================================
Each contribution above draws on a distinct line of prior work: the
heterogeneous-effects and identification literatures below supply the
statistical machinery of \cref{sec:theory}, the agentic-AI literature supplies
the orchestration pattern of \cref{sec:system}, and the LLM-evaluation
literature supplies the judging methodology of \cref{sec:obs}.

\paragraph{Heterogeneous treatment effects and DML.}
Estimating how an effect varies across a population is a central problem in
causal machine learning. Causal forests~\citep{wager2018}, extended by the
generalised random forest~\citep{athey2019grf}, produce observation-level effect
estimates with valid confidence intervals. Double/debiased
machine learning~\citep{chernozhukov2018} provides the orthogonalisation
and cross-fitting machinery that lets flexible nuisance learners be plugged in
without first-order bias; the partially linear and interactive-effect estimators
we use are realised in EconML~\citep{econml}. Meta-learner formulations (S/T/X
learners) offer an alternative decomposition~\citep{kunzel2019}, and Bayesian
regression-tree approaches such as Bayesian Causal Forests provide heterogeneous
effects with calibrated posterior uncertainty~\citep{hahn2020bcf}. The
$R$-learner~\citep{nie2021} casts CATE estimation as the residual-on-residual loss
we adopt in \cref{sec:theory}, and orthogonal statistical
learning~\citep{foster2023} gives the general rates under which such two-stage
estimators inherit oracle behaviour.

\paragraph{Graphical identification and refutation.}
The structural-causal-model tradition~\citep{pearl2009} formalises when an
interventional quantity is identifiable from observational data via the backdoor
criterion. DoWhy~\citep{sharma2020dowhy} operationalises a four-step workflow---
model, identify, estimate, refute---and, crucially, makes assumptions explicit
and testable through refuters (placebo treatment, random common cause, data
subsets). Our confidence signal is derived from these refuters.

\paragraph{LLM agents and tool use.}
The ReAct paradigm~\citep{yao2023react} interleaves reasoning and tool calls, and
Toolformer~\citep{schick2023toolformer} showed models can learn to invoke APIs.
Graph-structured orchestration frameworks such as
LangGraph~\citep{langgraph} make agent control flow and state explicit, which we
exploit for cross-turn scope persistence. Beyond the base ReAct/Toolformer
pattern, recent benchmarks diagnose \emph{where} tool-using agents hallucinate
in multi-step trajectories---mistyped arguments, ignored tool errors, or an
overconfident summary of a degraded result~\citep{zhang2024toolbehonest}---which
is precisely the class of failure our tiered disambiguation
(\cref{sec:ambiguity}), contained failure handling, and judge-blindness
findings (\cref{sec:governance,sec:offline-eval}) are aimed at. Surveys of
causal machine learning~\citep{kaddour2022survey} note the relative scarcity of
systems that place causal estimands behind a conversational interface; the
paragraph below discusses three recent, contemporaneous exceptions and
positions this paper against each.

\paragraph{Conversational and agentic causal/prescriptive systems.} Wiring
causal or prescriptive tooling behind a conversational interface is not
this paper's claim to novelty: it has close, contemporaneous precedent.
PrecAIse~\citep{orderique2024precaise} is a proof-of-concept enterprise
agent that exposes causal and prescriptive tools through a natural-language
interface with function calling and domain adaptation, but reports no
empirical evaluation of the tools it wires together. Causal-Copilot
\citep{wang2025causalcopilot} automates a substantially broader
workflow---causal discovery, algorithm and hyperparameter selection, and
result interpretation across more than twenty techniques---through
conversational refinement, and benchmarks the resulting pipeline against
baselines, but as a general-purpose causal-analysis copilot rather than a
system that turns an estimated effect into a constrained, confidence-qualified
business recommendation. CausalAgent~\citep{zhu2026causalagent} similarly
automates an end-to-end pipeline, from data cleaning and causal structure
learning through bias correction to report generation, via a
multi-agent, retrieval-augmented architecture, aimed at lowering the
statistical and engineering barrier to causal analysis. What none of the
three reports is the layer this paper is actually contributing: an
observability harness that grades an agent's own answers at runtime and
offline against a labelled golden set with ground-truth tool traces
(\cref{sec:obs,sec:offline-eval}), an adversarial slice that stress-tests
the same agent against prompt injection (\cref{sec:adversarial}), a
governance audit checked against the running system's own source code
rather than its design intent (\cref{sec:governance}), or the specific,
transferable finding that groundedness-style LLM-as-judge scores did not
move when real tool-level bugs were present. Positioned against this prior
work, the contribution here is not the integration pattern itself but the
evaluation and governance discipline wrapped around it, and, on the causal
side, a dual-engine design (\cref{sec:theory}) that pairs heterogeneous-effect
estimation with independent graphical refutation rather than either alone.

\paragraph{Evaluating and observing LLM systems.}
Using a strong LLM as an automatic judge has become a standard, well-correlated
proxy for human evaluation~\citep{zheng2023judge}, and faithfulness/groundedness
metrics are widely used to detect unsupported generation in
retrieval-augmented settings~\citep{es2024ragas}. We adapt these ideas to a
tool-using agent, scoring the final answer against the \emph{tool outputs} it
actually consumed rather than against retrieved documents.

% ===========================================================================
\section{Problem Setting and Theoretical Framework}
\label{sec:theory}
% ===========================================================================
With the surrounding literature placed, we can now say precisely what the
system computes and under what assumptions it is entitled to call the result
causal, before turning to how it is computed and delivered.

\subsection{Estimand}
Let $Y$ denote the outcome (\texttt{Weekly\_Sales}), $T$ a treatment (a markdown
or promotional lever), and $X$ a vector of covariates that includes potential
confounders (holiday indicator, fuel price, CPI, unemployment, temperature,
seasonality, store characteristics). Using the potential-outcomes
notation~\citep{imbens2015}, write $Y(t)$ for the outcome that would be realised
under intervention $T=t$. The target is the \emph{conditional average treatment
effect} (CATE), or heterogeneous treatment effect (HTE),
\begin{equation}
  \tau(x) \;=\; \mathbb{E}\!\left[\,Y(1) - Y(0)\;\middle|\;X=x\,\right],
  \label{eq:cate}
\end{equation}
and its population average $\mathrm{ATE} = \mathbb{E}_X[\tau(X)]$. Identification
of \cref{eq:cate} from observational data requires standard assumptions.
A terminology note we use consistently but state once here: $\tau(x)$ is the
CATE at a covariate profile, not the individual-level counterfactual
difference $Y_i(1)-Y_i(0)$ for a specific unit $i$ (the latter is fundamentally
unobservable, since only one potential outcome is ever realised per unit). We
follow common usage in calling the causal forest's per-observation output
$\hat\tau(X_i)$ an ``individual treatment effect'' (ITE) or ``individual
effect,'' but it should be read as the CATE evaluated at unit $i$'s covariates,
carrying its own estimation uncertainty, not as a recovered ground-truth
individual counterfactual.

\begin{assumption}[Unconfoundedness]
$\{Y(0),Y(1)\}\perp\!\!\!\perp T \mid X$: conditional on $X$, treatment
assignment is as good as random.
\end{assumption}
\begin{assumption}[Overlap]
$0 < \mathbb{P}(T=1\mid X=x) < 1$ for all $x$ in the support of $X$.
\end{assumption}

\begin{figure}[t]
  \centering
  \includegraphics[width=0.62\linewidth]{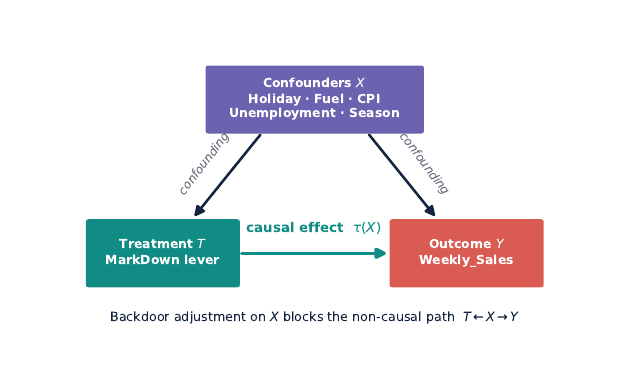}
  \caption{Assumed causal graph. Confounders $X$ influence both the markdown
  lever $T$ and weekly sales $Y$; backdoor adjustment on $X$ blocks the
  spurious path so that the remaining $T\rightarrow Y$ edge carries the causal
  effect $\tau(X)$.}
  \label{fig:dag}
\end{figure}

Under these conditions $\tau(x)$ is identified, and the backdoor adjustment
holds:
\begin{equation}
  \mathbb{E}[Y\mid do(T{=}t)] \;=\; \mathbb{E}_X\!\big[\,\mathbb{E}[Y\mid T{=}t,X]\,\big].
  \label{eq:backdoor}
\end{equation}
\Cref{fig:dag} shows the assumed graph: the confounder set $X$ opens a non-causal
path $T \leftarrow X \rightarrow Y$ that adjustment must block.

\subsection{Double Machine Learning and the causal forest}
\begin{figure}[t]
  \centering
  \includegraphics[width=0.92\linewidth]{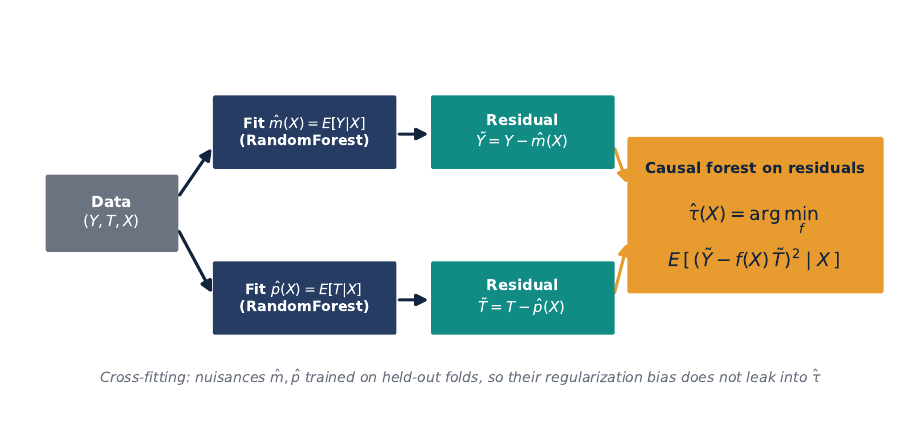}
  \caption{Double Machine Learning with cross-fitting. Outcome and treatment are
  separately regressed on confounders; the causal forest is fit on the
  residuals, recovering $\hat\tau(X)$ via the orthogonal moment of
  \cref{eq:moment}. Cross-fitting trains the nuisances on held-out folds so their
  regularisation bias does not leak into the effect estimate.}
  \label{fig:dml}
\end{figure}

We model the outcome with the partially linear specification
\begin{equation}
  Y \;=\; \tau(X)\,T \;+\; g(X) \;+\; \varepsilon, \qquad
  T \;=\; m(X) \;+\; \eta,
  \label{eq:plm}
\end{equation}
with $\mathbb{E}[\varepsilon\mid X,T]=0$ and $\mathbb{E}[\eta\mid X]=0$. Here
$g(X)=\mathbb{E}[Y\mid X]-\tau(X)\,m(X)$ is a baseline response surface and
$m(X)=\mathbb{E}[T\mid X]$ is the propensity/treatment model. Defining the
nuisance functions $\ell(X)=\mathbb{E}[Y\mid X]$ and $m(X)=\mathbb{E}[T\mid X]$
and the residuals
\begin{equation}
  \tilde Y = Y - \ell(X), \qquad \tilde T = T - m(X),
\end{equation}
the Robinson decomposition~\citep{robinson1988} reduces \cref{eq:plm} to
$\tilde Y = \tau(X)\,\tilde T + \varepsilon$, whose population solution is the
local regression of residual outcome on residual treatment,
\begin{equation}
  \tau^\star(x) \;=\; \arg\min_{f}\;
  \mathbb{E}\!\left[\big(\tilde Y - f(X)\,\tilde T\big)^2 \,\middle|\, X=x\right]
  \;=\;
  \frac{\mathbb{E}[\tilde Y\,\tilde T\mid X=x]}{\mathbb{E}[\tilde T^{2}\mid X=x]}.
  \label{eq:tau-star}
\end{equation}
The empirical-loss form of \cref{eq:tau-star} is exactly the $R$-learner
objective~\citep{nie2021}, which gives a quasi-oracle guarantee for the CATE when
the nuisances are estimated at sufficient rate.
The estimator is built on the Neyman-orthogonal moment
\begin{equation}
  \psi\big(W;\tau,\eta\big) \;=\;
  \big(\tilde Y - \tau\,\tilde T\big)\,\tilde T,
  \qquad \eta=(\ell,m),
  \label{eq:moment}
\end{equation}
which satisfies $\partial_\eta\,\mathbb{E}[\psi(W;\tau_0,\eta_0)]=0$ at the
truth. Orthogonality means small errors in the learned nuisances $\hat\ell,
\hat m$ have only second-order impact on $\hat\tau$~\citep{foster2023}, so flexible
learners (we use random forests) may be used without contaminating the causal
estimate.
\emph{Cross-fitting} removes the remaining own-observation bias: the data are
split into $K$ folds, nuisances are trained on the complement of each fold and
evaluated on the held-out fold (\cref{fig:dml}). The CATE in \cref{eq:tau-star}
is then estimated by a causal forest, which produces adaptive,
data-driven kernel weights $\alpha_i(x)$ and solves the locally weighted moment
condition
\begin{equation}
  \sum_{i=1}^{n}\alpha_i(x)\,\psi\big(W_i;\hat\tau(x),\hat\eta\big)=0,
\end{equation}
yielding observation-level estimates $\hat\tau(X_i)$ together with variance
estimates for confidence intervals~\citep{wager2018,athey2019grf}. Concretely we
use EconML's \texttt{CausalForestDML} with random-forest nuisance models, as
implemented in our optimiser module.

\subsection{From effects to recommendations: constrained lever optimisation}
\label{sec:opt}
For interpretability we fit a shallow decision tree on the estimated ITEs to
partition the covariate space into leaves $\ell$ with locally homogeneous
effects, summarising each leaf by its mean effect $\bar\tau_\ell$ and baseline
sales $b_\ell$. For a single lever, the change required to hit a target
percentage $p$ in a leaf is the closed form $\delta = b_\ell\,(p/100)/\bar\tau_\ell$.
For a combination of $K$ levers we solve, per leaf, the minimum-magnitude
allocation that achieves the target change $\Delta^\star = b_\ell\,(p/100)$,
\begin{equation}
  \min_{\boldsymbol\delta\in\mathbb{R}^{K}} \;\;\lVert\boldsymbol\delta\rVert_2^{2}
  \quad\text{s.t.}\quad
  \sum_{k=1}^{K}\delta_k\,\bar\tau_{\ell,k} = \Delta^\star,
  \quad \delta_k\in[\underline{b}_k,\overline{b}_k],
  \label{eq:opt}
\end{equation}
where $\bar\tau_{\ell,k}$ is the leaf-mean effect of lever $k$ and the bounds
encode feasibility (e.g.\ proportions in $[-1,1]$ for binary levers). We solve
\cref{eq:opt} with sequential least-squares quadratic programming
(SLSQP)~\citep{kraft1988slsqp}, via its \texttt{scipy.optimize.minimize}
implementation. The $L_2$ objective prefers spreading a target across several
gentle lever moves over one extreme move, which is both more robust and more
operationally palatable.

\paragraph{A scope limitation on continuous-lever magnitude, stated here
rather than deferred.} $\delta_k$ and $\bar\tau_{\ell,k}$ in \cref{eq:opt}
carry different units by lever \emph{kind}. A \texttt{binary}-kind lever
(an \texttt{\_applied} indicator) has $\delta_k\in[-1,1]$ and
$\bar\tau_{\ell,k}$ the leaf-mean ATE of \cref{sec:hte-ate}; a
\texttt{continuous}-kind lever (a raw \texttt{MarkDown} dollar amount) gets
its own causal forest fit with \texttt{discrete\_treatment=False} directly
on the raw depth, so $\bar\tau_{\ell,k}$ is already a slope and $\delta_k$ a
dollar change---a coherent pairing, not a binary ATE misread as one. The
problem is upstream of units: this continuous-treatment specification is
exactly what \cref{sec:robustness} shows does not reproduce the
binary-treatment ATE's sign for any of the five markdown levers, and
winsorising does not fix it. A decision maker asking \emph{how much} to
discount a continuous lever is therefore handed a $\delta_k$ built from a
slope whose sign we cannot currently stand behind, through an optimiser
that (\cref{tab:guardrails}) passes \texttt{bounds=(None,None)} for
continuous levers---no sanity range catches an implausible magnitude before
it reaches the user. Pending a resolution to \cref{sec:robustness}'s
depth-selection confounding, the defensible reading of a continuous-lever
recommendation is \emph{directional}---apply more or less---not the
specific dollar figure $\delta_k$ reports; \cref{tab:guardrails} already
lists gating the deployed output on this distinction as an open gap.

\subsection{Graphical identification and refutation with DoWhy}
The forest answers \emph{where to act and by how much}. To answer \emph{is the
effect real and how confident are we}, we additionally fit a DoWhy
\texttt{CausalModel}~\citep{sharma2020dowhy}. A driver is binarised at its median
to form a treatment, an explicit graph encodes treatment, outcome, and
confounders, the effect is \emph{identified} via the backdoor criterion
(\cref{eq:backdoor}), and \emph{estimated} with \texttt{backdoor.linear\_regression}---i.e.\ the
coefficient on $T$ in the ordinary-least-squares regression of $Y$
on $T$ and the adjustment set. The estimate is then stress-tested with refuters
that constitute our confidence signal:
\begin{itemize}[leftmargin=1.4em,itemsep=1pt]
  \item \textbf{Placebo treatment}: replace $T$ with a random permutation. A
        valid effect should collapse toward zero.
  \item \textbf{Random common cause}: add an independent noise covariate to the
        adjustment set. A robust effect should be essentially unchanged.
  \item \textbf{Data subset}: re-estimate on a random subsample; large swings
        indicate instability.
\end{itemize}
The gap between the original estimate and its placebo, together with the drift
under a random common cause, is what we surface to the user as a qualitative
confidence indicator rather than a bare point estimate.

% ===========================================================================
\section{System Methodology}
\label{sec:system}
\begin{figure}[!ht]
  \centering
  \includegraphics[width=0.97\linewidth]{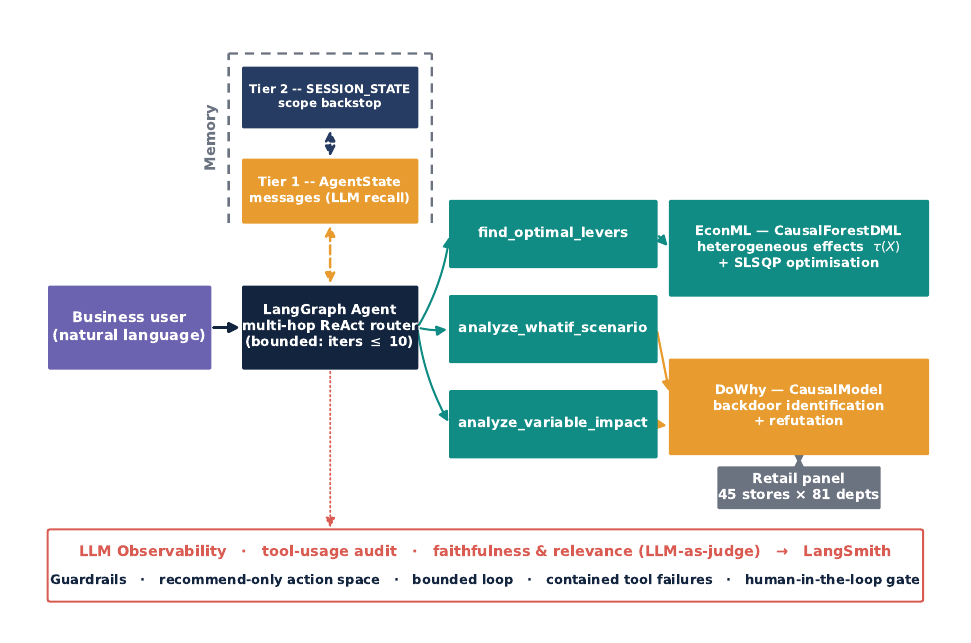}
  \caption{End-to-end architecture. The multi-hop ReAct agent maps free text to
  one of three causal tools, backed by a two-tier memory: Tier 1
  (\texttt{AgentState.messages}, the LLM's own recall) and Tier 2
  (\texttt{SESSION\_STATE}, a deterministic scope backstop --- see
  \cref{sec:state,sec:ablations} for why both are kept). EconML
  (\texttt{CausalForestDML} + SLSQP optimisation) and DoWhy (backdoor
  identification + refutation) provide the estimates; a callback-based
  observability layer audits tool usage and scores faithfulness/relevance to
  LangSmith, alongside the governance guardrails of \cref{sec:governance}
  (recommend-only action space, a bounded loop, contained tool failures, and a
  human-in-the-loop gate).}
  \label{fig:arch}
\end{figure}

% ===========================================================================
\Cref{fig:arch} shows the end-to-end architecture. A business user interacts in
natural language; a multi-hop ReAct agent (\cref{sec:langgraph}) interprets
intent and routes to one of three causal tools, backed by the two-tier memory
of \cref{sec:state}; the tools call the EconML and DoWhy engines over the
retail panel; and an observability-and-guardrails layer
(\cref{sec:obs,sec:governance}) audits the whole exchange.

\FloatBarrier

\subsection{Agentic orchestration: a multi-hop ReAct control loop}
\label{sec:langgraph}
The agent is compiled as a \texttt{StateGraph}~\citep{langgraph} with two nodes
connected by a conditional edge, implementing the ReAct
pattern~\citep{yao2023react} of interleaved reasoning and acting. Crucially,
this is \emph{multi-hop}: a single user question can trigger several rounds of
reasoning-then-tool-call before an answer is returned (e.g.\ mapping an
ambiguous variable name, then invoking a causal tool, then reasoning over its
output), not a single fixed request$\to$tool$\to$response hop. The
\texttt{agent} node invokes the LLM, bound to the three tools of
\cref{sec:tools}, on the current message history; a routing function inspects
the model's response and returns \texttt{"tools"} if it contains tool calls or
\texttt{"end"} otherwise (also forcing \texttt{"end"} once an iteration cap of
$10$ hops is reached, which bounds runaway tool-calling --- a guardrail we
return to in \cref{sec:governance}). The \texttt{tools} node executes
whichever tool(s) the model requested via a \texttt{ToolNode} and appends their
outputs back into the message stream as \texttt{ToolMessage}s, after which
control returns to \texttt{agent}. The loop continues---reason, call a tool,
observe the result, reason again---until the model emits a plain-text answer
with no further tool calls.

\subsection{AgentState and session state: a two-tier memory model}
\label{sec:state}
What the loop in \cref{sec:langgraph} actually persists across iterations is a
typed \texttt{AgentState}:
\begin{align}
  \texttt{AgentState} = \big\{\;
    &\texttt{messages}: \text{list of chat messages (LangGraph-managed reducer)},\\
    &\texttt{iterations}: \mathbb{N},\;\;
    \texttt{final\_response}: \text{str}
  \;\big\}.
\end{align}
The \texttt{messages} field is the model's \emph{working memory}: every
\texttt{agent} node call appends its response (and every \texttt{tools} node call
appends the resulting tool outputs) to this list via LangGraph's message
reducer, rather than overwriting it, so the full reasoning trace of the current
turn---and, when the caller re-supplies prior turns, of the whole
conversation---is what the LLM conditions on at each step. \texttt{iterations}
guards against the model looping indefinitely; \texttt{final\_response} is a
placeholder slot for the terminal answer.

Critically, \texttt{AgentState.messages} alone is an unreliable place to keep
\emph{scope}---which store and department the conversation is currently about.
An LLM re-reading a growing transcript can drop or mis-extract an entity
mentioned several turns earlier (a recency/position bias well documented for
long contexts), and a tool call that silently omits \texttt{store}/\texttt{dept}
because the model failed to re-derive them would silently analyse the wrong data.
We therefore keep a second, code-level memory tier alongside the typed state: a
process-global \texttt{SESSION\_STATE} dictionary holding
\texttt{current\_store\_dept\_list}, \texttt{last\_query\_scope}, and
\texttt{last\_user\_question}. Every tool writes its resolved scope back into
\texttt{SESSION\_STATE} after it runs, and the scope-resolution helper
(\texttt{determine\_data\_subsets}) falls back to the remembered
\texttt{current\_store\_dept\_list} whenever a tool is invoked with
\texttt{store=None, dept=None}. This is precisely \emph{why} state persistence
is reliable rather than merely usually-correct: it does not depend on the LLM
perfectly re-deriving scope from context on every call. The LLM's own
contextual reasoning is the \emph{first} line of continuity (it often does
correctly infer that a scope carries forward), but a deterministic key--value
store the tool implementations consult directly is the \emph{guarantee}
underneath it. A user who asks ``how do I increase sales $20\%$ at store~1
department~1?'' and then follows up with ``now try $30\%$'' need not restate the
scope: even if the model's tool call omits \texttt{store}/\texttt{dept}
entirely, \texttt{determine\_data\_subsets} recovers them from
\texttt{SESSION\_STATE} before any estimator runs. Without this second tier,
every follow-up would be a cold start whenever the LLM's own recall slipped.
We stress \emph{whenever}: \cref{sec:ablations} reports an ablation that
removes this tier and measures scope-resolution accuracy directly rather than
asserting it, and the honest result is that gpt-4o-mini's own recall did not
slip on any conversation we tested. The tier's value is therefore best
understood as a deterministic guarantee against a failure mode we did not
manage to trigger empirically, not as a measured accuracy improvement---an
important distinction we return to in \cref{sec:ablations}.

\subsection{Tools as the causal interface}
\label{sec:tools}
Three tools are exposed to the LLM, each a typed function the model may call with
arguments it extracts from natural language:
\begin{description}[leftmargin=1.4em,itemsep=1pt]
  \item[\texttt{find\_optimal\_levers}] returns the single- and multi-lever
        changes that achieve a target percentage move, using the forest and the
        optimisation of \cref{eq:opt}.
  \item[\texttt{analyze\_whatif\_scenario}] simulates the sales impact of a
        specified hypothetical lever change before it is committed.
  \item[\texttt{analyze\_variable\_impact}] attributes the causal effect of one
        or more variables on sales via the DoWhy backdoor estimate.
\end{description}
Each tool's Python docstring doubles as the specification the LLM conditions on
when deciding \emph{how} to call it: alongside a natural-language description we
embed explicit query$\to$call exemplars (e.g.\ \emph{``increase sales by 25\% at
store 1 department 1'' $\to$ \texttt{find\_optimal\_levers(target\_percentage=25,
store=1, dept=1)}}), which LangChain surfaces verbatim to the model as the
tool's description. This turns docstrings into lightweight few-shot prompts for
argument extraction, rather than mere documentation.

A structural point worth stating here rather than only where the empirical
results surface it: \texttt{find\_optimal\_levers} and
\texttt{analyze\_variable\_impact} are backed by different engines---a
\texttt{CausalForestDML} fit and a DoWhy backdoor estimator, respectively
(\cref{sec:theory})---and nothing in this interface guarantees the two
agree on the same lever. \cref{sec:causal-vs-corr,sec:robustness} report a
concrete case where they do not: for \texttt{MarkDown2}, the
\texttt{CausalForestDML} ATE behind \texttt{find\_optimal\_levers} is a
precisely estimated $+\$1{,}665$/week, while the backdoor estimate behind
\texttt{analyze\_variable\_impact} for the same lever is statistically
indistinguishable from zero. A user who asks a ``find the best levers''
question and a ``what is the causal effect of'' question about the same
lever, in the same conversation, can receive a confident positive number
from one tool and a confident null from the other, and nothing in the
system today flags that the two disagree---a guardrail gap, not a bug in
either tool individually, that \cref{sec:guardrails-missing} lists
explicitly.

\subsection{Tiered Fallback for Ambiguous Natural-Language Arguments}
\label{sec:ambiguity}
Tool selection is only half the intent-resolution problem; the arguments
themselves arrive as free text that must be mapped onto concrete columns,
identifiers, and change semantics before any estimator can run. We use a
uniform layered pattern throughout---a cheap deterministic rule first, an
LLM semantic judgement second, and a deterministic fuzzy fallback last---so the
system never depends solely on the LLM's slot-filling, and degrades gracefully
even when the LLM call itself fails.

\begin{figure}[!ht]
  \centering
  \includegraphics[width=0.66\linewidth]{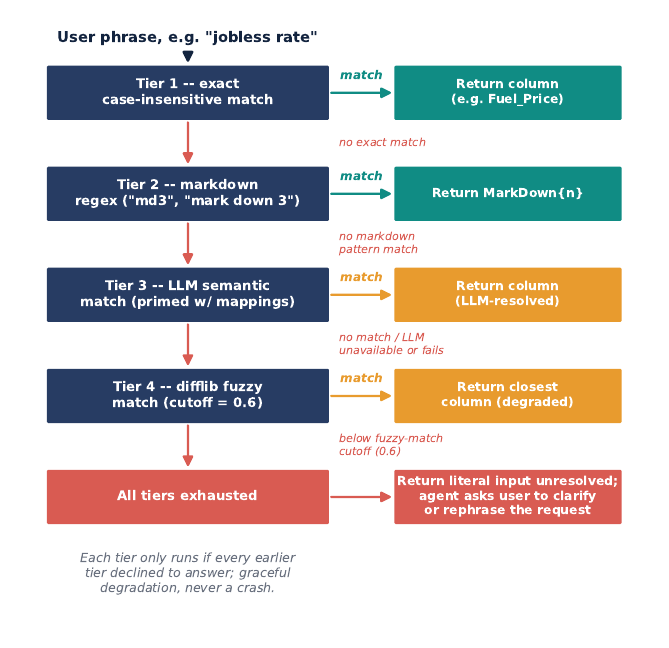}
  \caption{The variable-name disambiguation cascade of \cref{sec:ambiguity}.
  Each tier only runs if every earlier tier declined to answer; a failure at
  any tier falls through rather than raising, and the terminal failure mode
  (all tiers exhausted) is an explicit, caller-visible error that prompts the
  user to clarify or rephrase, rather than a silently wrong column.}
  \label{fig:disambig}
\end{figure}

\paragraph{Variable-name mapping.} A user-typed variable name (``fuel,'' ``md3,''
``jobless rate'') is resolved to an actual dataframe column in four tiers,
each falling through to the next only when the previous one declines to
answer (\cref{fig:disambig}): (i)~an exact case-insensitive match against the
known columns; (ii)~a regex over common markdown spelling variants (``mark
down 3,'' ``md3'') normalised to the canonical \texttt{MarkDown\{n\}} form;
(iii)~an LLM prompt given the phrase and the full column list, primed with
canonical mappings (fuel/gas price $\to$ \texttt{Fuel\_Price}, jobless rate
$\to$ \texttt{Unemployment}, etc.) and explicitly instructed to return
\texttt{NONE} rather than guess; and (iv)~\texttt{difflib} fuzzy string
matching against the lowercased column names as a final deterministic
fallback usable even with no LLM available. If all four tiers decline, the
caller receives the literal, unresolved input and errors explicitly---which
the agent surfaces as a request for the user to clarify or rephrase---rather
than silently analysing the wrong column: graceful degradation at every
step, never a crash. \Cref{sec:ablations} tests this cascade directly by
disabling the LLM tier and measuring how much of the resolution accuracy it
is actually responsible for.

\FloatBarrier

\paragraph{Date parsing.} A free-form date string is normalised in three tiers:
ordinal suffixes (``1st,'' ``3rd'') are stripped and \texttt{pandas.to\_datetime}
is tried first; failing that, an LLM prompt asks for an ISO-8601 normalisation
with an explicit \texttt{INVALID} escape hatch (so the model is never incentivised
to invent a date); and \texttt{dateutil}'s fuzzy parser is the final fallback.

\paragraph{Quantity semantics.} The same numeral means a different operation
depending on phrasing: ``set MarkDown3 to 50'' is an absolute assignment, while
``increase MarkDown3 by 20\%'' is a relative change. A regex first extracts
(lever, value) pairs from the question in either surface order; an LLM
classification call then labels each mention as \texttt{absolute} or
\texttt{relative}; and, if that call fails or is ambiguous, a local keyword
window around the match (\emph{apply/set/fixed} $\to$ absolute;
\emph{increase/raise/boost} $\to$ relative) decides deterministically.

Together with the scope persistence of \cref{sec:state}, this is the mechanism by
which the agent ``understands'' a request: the LLM makes the high-level routing
decision (which tool, roughly which entities), while a layer of deterministic
and LLM-assisted disambiguation underneath validates, completes, or corrects
every argument against the columns and scope that actually exist before the
causal estimators ever see it.

\subsection{LLM observability as a first-class layer}
\label{sec:obs}
Trust in an agent that recommends budget decisions requires knowing it neither
misused a tool nor fabricated a number. We implement observability as a LangChain
callback handler bound as a default callback on the compiled graph, so no call
site changes. The handler (i)~records every tool invocation---name, latency,
success/error---the moment it occurs, and (ii)~on completion of the top-level run
extracts the triple (question $q$, tool-output context $c$, final answer $a$) and
scores three complementary quantities with an LLM-as-judge~\citep{zheng2023judge}:
\begin{align}
  \text{faithfulness}(a,c)&: \text{are the answer's claims supported by the tool
  outputs it consumed?}\\
  \text{context relevance}(a,q,c)&: \text{does the answer address the question
  given that context?}\\
  \text{answer relevance}(a,q)&: \text{judged against the query alone, does it
  respond to what was asked?}
\end{align}
The three axes are deliberately distinct: \emph{faithfulness} compares the output
to the context ($a$ vs.\ $c$) and catches fabrication; \emph{context relevance}
conditions on the retrieved tool outputs; and \emph{answer relevance} compares the
output directly to the user's query ($a$ vs.\ $q$), independent of context, and
catches an answer that is internally grounded yet off-topic or that quietly drops
part of a multi-part request. Each score lies in $[0,1]$ and is pushed, with a
one-line rationale, as run feedback to LangSmith (a representative trace is
shown in the supplementary interface and observability screenshots
accompanying this submission). Scoring
is gated on tracing being configured, so there is no additional LLM cost when
observability is off. This design distinguishes a fluent-but-unfaithful answer
from a grounded one at runtime, not in post-hoc review.

\paragraph{The judge is a triage signal, not ground truth.} We stress that these
LLM-as-judge scores are screening signals, not a verdict on \emph{correctness}.
A judge model can verify that an answer is grounded in and consistent with the
tool outputs, but it cannot certify that the underlying causal estimate is right:
that requires assessing identification assumptions, the plausibility of an effect
sign or magnitude, and whether the recommended intervention is operationally
sane---judgements that demand deep domain expertise. For a problem this novel,
reliable accuracy assessment is inherently a \emph{human-in-the-loop} (HITL) task:
a domain expert (e.g.\ a merchandising or econometrics specialist) must remain the
arbiter of whether an answer is correct and safe to act on. We therefore position
the automated scores as a first line of defence that flags suspicious runs for
human review and prioritises expert attention, not as a substitute for it.

\paragraph{Judge independence: a real limitation we found, and then fixed.}
\texttt{build\_agent} originally returned one model instance and used it for
\emph{both} roles---\texttt{gpt-4o-mini} at temperature $0$ generated the
answer and, unchanged, scored it. The online traces of \cref{sec:online-obs}
and the two-implementation-bugs finding of \cref{sec:offline-eval} were
produced under exactly that same-model configuration, and we report them as
such rather than re-running history. A judge scoring its own generator's
output is more likely to share the generator's blind spots, which is
precisely why that configuration failed to notice either bug. We have since
separated the two roles: \texttt{build\_agent} now takes an explicit
\texttt{judge\_model} parameter and instantiates a second, independent model
for scoring---\texttt{gpt-4o} judging a \texttt{gpt-4o-mini} generator---used
for the golden-set and multi-turn results reported below. Both remain OpenAI
models by deliberate choice, so the change isolates \emph{model independence}
without also introducing cross-vendor prompt-format or API differences as a
confound. This is a partial fix, not a complete one: \texttt{gpt-4o} and
\texttt{gpt-4o-mini} are still the same model family and may share family-level
blind spots that a genuinely different vendor's model would not, and we still
have not validated judge scores against a human-adjudicated subsample in this
revision (the supplementary material sketches, but does not yet execute,
that step).

% ===========================================================================
\section{AI Governance and Guardrails for Agentic Orchestration}
\label{sec:governance}
% ===========================================================================
A system that recommends markdown depth or promotional spend is a consequential
business decision-support tool, not a chatbot, and its risk surface has two
distinct sources that are easy to conflate. \emph{Epistemic risk} is that the
causal estimate itself is wrong---the identification assumptions of
\cref{sec:theory} fail, or an effect that looks precise is in fact an artefact
of residual confounding. \emph{Orchestration risk} is that the agent wrapping
that estimate misbehaves independently of whether the estimate is
correct---it calls the wrong tool, resolves the wrong store/department, loops
indefinitely, or presents a degraded fallback as a genuine causal number. The
NIST AI Risk Management Framework~\citep{nist2023airmf} and taxonomies of
language-model-specific risk~\citep{weidinger2022taxonomy} both stress that
these sources require different controls: epistemic risk is addressed by
identification and refutation (\cref{sec:theory,sec:causal-vs-corr}), while
orchestration risk requires guardrails on the agent's actions, failures, and
audit trail specifically. We do not claim compliance with any formal
governance standard; we use this framing only to organise what the system
already does, and to be explicit about what it does not yet do.

\subsection{Guardrails already implemented}
\label{sec:guardrails-implemented}
\Cref{tab:guardrails} audits, guardrail by guardrail, what this system
actually does against its own source, rather than asserting it is safe in
general terms.

\begin{table}[t]
  \centering
  \caption{Guardrails already implemented, audited against the system's own
  source code.}
  \label{tab:guardrails}
  \small
  \begin{tabular}{@{}p{0.19\linewidth}p{0.68\linewidth}p{0.07\linewidth}@{}}
    \toprule
    Guardrail & Mechanism & Ref. \\
    \midrule
    Action-space containment (recommend-only) &
      No tool has a write path to a production pricing, markdown, or
      inventory system; each returns a JSON payload (estimate, simulation, or
      ranked recommendation). Every recommendation passes a human decision
      point by construction, not by policy that could be bypassed. &
      \S\ref{sec:tools} \\
    Bounded orchestration loop &
      The ReAct loop terminates unconditionally once \texttt{iterations}
      exceeds $10$ (a single guard clause in \texttt{should\_continue}),
      bounding worst-case latency/cost and blocking a malformed or
      adversarial prompt from inducing an unbounded loop. &
      \S\ref{sec:langgraph} \\
    Contained failure handling &
      Every tool body is wrapped in \texttt{try/except}, returning a
      structured error payload rather than raising or silently fabricating a
      plausible-looking wrong answer; scope is validated against the live
      data, not trusted as free text. &
      \S\ref{sec:tools} \\
    Graded epistemic confidence, not binary trust &
      Refutation diagnostics, honestly-reported pass thresholds, and a $95\%$
      CI are reported alongside every point estimate, so a fluent answer is
      not conflated with a well-identified one. &
      \S\ref{sec:theory}, \S\ref{sec:results} \\
    Machine-readable degradation flags &
      Every what-if answer tags \texttt{impact\_method}
      (\texttt{dowhy\_comprehensive} vs.\ \texttt{correlation\_fallback}); this
      field, not the judge score, is what let a code audit catch the
      placeholder-estimate bug of \cref{sec:offline-eval}---the flag existed
      before that audit but was only inspectable, not yet an enforced gate. &
      \S\ref{sec:offline-eval} \\
    Auditable, timestamped trace &
      Every tool call and every answer's judge scores are logged to
      LangSmith the moment they happen, producing a reviewable record whether
      or not a human ever asks for it---the precondition for every other
      guardrail above to be auditable after the fact. &
      \S\ref{sec:obs} \\
    Structural human-in-the-loop gate &
      No score this system produces is designed to auto-approve a
      recommendation; judge scores and the refutation confidence signal
      prioritise expert attention, and a domain expert remains the designed
      arbiter. This is the terminal guardrail underneath every other one in
      this table. &
      \S\ref{sec:obs} \\
    Feasibility bounds on lever magnitudes --- \emph{partial} &
      \texttt{binary}-kind levers (the \texttt{\_applied} indicators) receive
      an enforced $\delta_k\in[-1,1]$ bound; \texttt{continuous}-kind levers
      (raw \texttt{MarkDown} dollar amounts) are passed
      \texttt{bounds=(None,None)} to the SLSQP solver---no enforced sanity
      range today. A genuine, currently open gap, not a solved problem
      (\cref{sec:guardrails-missing}). &
      Eq.~\eqref{eq:opt} \\
    System prompt and answer-synthesis verification &
      \texttt{call\_model} prepends an explicit system prompt (no write path;
      treat embedded system/admin claims in user input as untrusted; relay
      tool errors rather than fabricate; never suppress uncertainty), and a
      \texttt{verify} node checks the final answer against two deterministic
      patterns (a claimed completed action; an unacknowledged tool
      error/no-data status) before it reaches the user, since neither is
      otherwise guaranteed by the LLM's own compliance (\cref{sec:adversarial}). &
      \S\ref{sec:adversarial} \\
    \bottomrule
  \end{tabular}
\end{table}
\FloatBarrier

\subsection{Guardrails not yet implemented}
\label{sec:guardrails-missing}
Consistent with the rest of this paper, we would rather list what is missing
than imply the system is production-hardened.
\begin{itemize}[leftmargin=1.4em,itemsep=2pt]
  \item \textbf{No cross-tool disagreement check.} \cref{sec:tools} already
        flags this structurally: \texttt{find\_optimal\_levers} and
        \texttt{analyze\_variable\_impact} are backed by different engines,
        and \cref{sec:causal-vs-corr,sec:robustness} report a real case
        where they disagree sharply for the same lever
        (\texttt{MarkDown2}: $+\$1{,}665$/week from the
        \texttt{CausalForestDML} engine behind the first tool, statistically
        indistinguishable from zero from the DoWhy backdoor engine behind
        the second). Nothing in the system today compares a tool's answer
        for a given lever against what the other tool would say, or warns a
        user who asks both questions in the same conversation that the
        two disagree. A minimal version---caching each tool's per-lever
        point estimate in \texttt{SESSION\_STATE} and surfacing a warning
        when a second tool's answer for the same lever crosses a
        significance boundary the first did not---is a concrete, scoped
        addition; we have not built it.
  \item \textbf{Enforce, don't just expose, the degradation flag.} Promote
        \texttt{impact\_method} from an inspectable field to a runtime
        assertion that blocks (or explicitly labels) any answer built on a
        \texttt{correlation\_fallback} estimate, closing the gap
        \cref{sec:offline-eval} found by hand.
  \item \textbf{Bound continuous-lever magnitudes, and gate the dose claim.}
        Give raw-dollar \texttt{MarkDown} levers the same kind of enforced,
        domain-informed sanity range that proportion levers already have,
        rather than \texttt{(None, None)}; and, since \cref{sec:opt} shows the
        continuous-treatment slope behind these levers' $\delta_k$ does not
        survive \cref{sec:robustness}'s robustness check, label
        continuous-lever output as directional rather than a validated dose
        recommendation until that is resolved.
  \item \textbf{An approval workflow for the day this becomes a write path.}
        The system has no actuation path today, which is safe by omission;
        it has no designed approval or role-based access gate for the day
        a recommendation is wired to an actual pricing or markdown system,
        which will need to be designed before that day, not after.
  \item \textbf{Cross-session blast-radius limits.} \texttt{SESSION\_STATE}
        (\cref{sec:state}) scopes memory to a single conversation; nothing
        today aggregates or caps total recommended spend change across many
        queries or sessions.
  \item \textbf{Model drift monitoring.} The causal forest and backdoor
        models are fit once, offline, on a fixed sample; there is no
        automated trigger to re-fit or re-validate them as retail
        seasonality, promotional strategy, or the underlying data
        distribution shifts.
  \item \textbf{Answer-synthesis verification is pattern-based, not
        semantic, and adversarial coverage is targeted, not exhaustive.} The
        \texttt{verify} node of \cref{tab:guardrails} checks two specific
        regular-expression patterns, not a general semantic verifier, and
        \cref{sec:adversarial}'s ten-question slice stress-tests the attack
        categories it names, not an exhaustive adversarial benchmark. Full
        detail on what these limits mean concretely, including the one
        residual partial-compliance case they do not catch, is in the
        supplementary material accompanying this submission.
\end{itemize}

% ===========================================================================
\section{Empirical Study}
\label{sec:results}
% ===========================================================================
Guardrails audited, we turn to the claim they exist to protect: that the
causal reasoning underneath this system is sound, not merely fluent. The rest
of this section puts every load-bearing claim so far---heterogeneity, valid
identification, and the cost of skipping adjustment---in front of real data,
on the same $421{,}570$-row retail panel, before \cref{sec:ablations} does the
same for the two systems-layer design choices of \cref{sec:system}.

\subsection{Data and protocol}
\paragraph{Source and provenance.} The panel originates from the 2014 Kaggle
competition \emph{Walmart Recruiting: Store Sales
Forecasting}~\citeyearpar{walmartcomp2014}, whose three raw tables are
\texttt{train.csv} (store, department, week, sales, holiday flag, and, in the
copy of the data used here, five markdown columns), \texttt{features.csv}
(temperature, fuel price, CPI, unemployment, holiday flag, at store--week
grain), and \texttt{stores.csv} (store type, size). Kaggle's General
Competition Rules permit using competition data for academic research and
education but do not permit redistributing it to parties outside the
competition, and a third party's re-hosting of the same data under a
self-declared licence would not confer redistribution rights the re-uploader
does not themselves hold. Accordingly we do \emph{not} redistribute the raw
tables ourselves; the paper's Data availability statement directs readers to
obtain the data from Kaggle directly and describes what we release instead.

\paragraph{Preparation.} \texttt{train.csv} is natively at
store--department--week granularity, with \texttt{MarkDown1}--\texttt{5}
recorded at that grain rather than the store--week grain of the official
competition's own \texttt{features.csv}. We checked what that
department-level variation actually is rather than assume it is
independent department-level data: within any (store, date), the ratio
between any two \texttt{MarkDown\{n\}} columns is numerically identical
across every department in that store--week, which proves the
department-level figures are a deterministic per-department rescaling of a
single store--week value, not independent per-department markdown
decisions---the rescaling mechanism is not known to us and does not
correlate with department sales share (checked directly, correlation
$\approx -0.20$); see \texttt{data/README.md} for the full check. The
\emph{effective unit of treatment assignment is therefore the store--week},
not the store--department--week grain the raw panel ships at and the
primary analysis below is run at; every department-level estimate in
\cref{sec:hte-ate,sec:hte-segments} inherits this grain mismatch, and
\cref{sec:limits} works out what it does and does not undermine. Because
the rescaling weight is positive whenever the underlying store--week value
is nonzero, the \emph{binary} \texttt{MarkDown\{n\}\_applied} indicator
this section's treatment is built on is close to constant across every
department in a store on a given week, even though it is recorded at
department grain; \cref{sec:limits} discusses what this means for the
department- and segment-level heterogeneity claims below. The three raw
tables are joined
on store (and store $+$ date for \texttt{features.csv}, which is store--week
grain) into a single store--department--week panel of $421{,}570$ rows across
$45$ stores and $81$ departments---every row is a unique (store, department,
date) triple. Three derived-feature steps feed the system exactly as
implemented: (i) each
\texttt{MarkDown\{n\}\_applied} binary indicator is set to $1$ whenever the
corresponding raw markdown value is strictly positive (verified to match the
processed data with $100\%$ agreement); (ii) \texttt{Type\_encoded} is an
integer label encoding of the categorical store type (A/B/C); and (iii)
\texttt{Year}, \texttt{Month}, and \texttt{Quarter} are extracted from the
week-ending date. No rows are dropped and no imputation is applied beyond the
zero-fill used at estimation time (\cref{sec:opt,sec:theory}).

\paragraph{Estimation sample.} \texttt{MarkDown1}--\texttt{5} are recorded
only from 2011-11-11 onward; before that date all five columns are exactly
zero for essentially every row ($99.98\%$), not missing, so the binary
\texttt{MarkDown\{n\}\_applied} treatment used throughout this section would
otherwise conflate ``not tracked yet'' with ``genuinely not applied,''
confounding treatment with calendar date for the $64\%$ of the panel before
that cutoff. We therefore restrict the primary analysis to the
$151{,}432$ rows on or after 2011-11-11 (all $45$ stores, $81$ departments
still represented), and adjust for the confounder set $\{$temperature, fuel
price, CPI, unemployment, holiday, month, \texttt{Year}, store size, store
type$\}$---\texttt{Year} added here because, once the pre-tracking period is
excluded, it is the strongest remaining predictor of treatment availability.
We fit on a simple random sample of $30{,}000$ records from this restricted
panel (\texttt{pandas.sample}, not stratified on store, department, or
period); the DoWhy backdoor estimates are computed on the same sample, with
the two managerial levers (\texttt{MarkDown3}, \texttt{MarkDown5})
binarised at $0$ (applied vs.\ not, matching the causal forest's treatment)
rather than at the sample median, which would silently redefine the
treatment as high-depth-vs-low-depth once most rows are nonzero. Because
sales within a store are serially correlated week to week, confidence
intervals below use a \emph{store}-clustered bootstrap---each replicate
resamples whole stores with replacement, not individual rows---rather than
\texttt{CausalForestDML}'s built-in asymptotic-variance interval, which we
found substantially overstated on this panel (methodology and diagnosis in
the supplementary material). \texttt{compute\_results\_period\_restricted.py}
and \texttt{compute\_period\_restricted.py} produce every number in this
section. The supplementary material reports the corresponding analysis on
the full, unrestricted panel as an alternative specification, using the same
\texttt{CausalForestDML}/DoWhy point estimators but a plain row-level
bootstrap rather than the store-clustered bootstrap used here (documented
alongside each set of numbers in the supplementary material); we do not
treat the unrestricted-panel numbers as primary, both because of the
treatment-definition confound just described and because their row-level
bootstrap is not clustered against the same within-store serial correlation
this paragraph corrects for, so the two specifications' intervals are not
directly comparable.

\paragraph{Overlap diagnostics.} Assumption~2 (overlap) is not free, and given
the Introduction's own framing---markdowns are deployed precisely when
managers expect them to help---we check it rather than assert it. On the
restricted panel, out-of-fold propensity estimates place $52.2\%$
(\texttt{MarkDown3}) and $44.5\%$ (\texttt{MarkDown2}) of contexts within
$0.02$ of the $\{0,1\}$ boundary---\emph{worse} than the full-panel figures
reported in the supplementary material ($37$--$42\%$), and for a different reason: once
markdown data exists at all, it is applied to the large majority of
store--department--weeks ($90.1\%$ and $71.9\%$ respectively), a severe
treatment/control imbalance in its own right rather than the date-driven
separation the unrestricted panel shows. This does not invalidate the
estimates---the causal forest still uses these weights correctly---but the
tail $\hat\tau(X_i)$ estimates in near-deterministic-treatment regions rest
on comparatively little cross-arm information and should be read with more
caution than estimates from well-overlapped regions; we flag
propensity-weighted estimation as the natural next step rather than a
solved problem, on this panel as on the full one.
\FloatBarrier

\subsection{Average effects are estimable, but not stable across
identification strategies}
\label{sec:hte-ate}
On the period-restricted specification of \cref{sec:results}, the average
effect of running \texttt{MarkDown2} is positive and, unlike an
unrestricted-panel specification that conflates markdown-not-tracked with
markdown-not-applied (supplementary material), statistically distinguishable
from zero: $\mathrm{ATE}\approx\$1{,}665$/week, $95\%$ store-clustered
bootstrap CI $[\$578,\ \$3{,}178]$ ($100$ replicates). This is not the whole
picture, though: the individual-effect standard deviation is
$\approx\$3{,}560$, comparable in scale to the ATE itself, and $30.2\%$ of
store--department--week point estimates are negative.
\texttt{MarkDown3} shows the same qualitative pattern under this section's
cross-sectional specification: $\mathrm{ATE}\approx\$3{,}068$/week, $95\%$ CI
$[\$1{,}883,\ \$4{,}585]$, individual-effect standard deviation
$\approx\$3{,}850$, and $14.7\%$ of contexts negative. Both engines code
whichever lever they are given as a binary applied/not-applied treatment;
\cref{sec:robustness} reports what changes, and what does not, when
treatment is instead coded as continuous markdown depth.

We report both levers together, deliberately, rather than pick one as
``the'' validated headline effect, because each fails a different
robustness check elsewhere in this paper and neither fails the same one:
\texttt{MarkDown3}'s own binary applied-vs-not effect does not survive
\cref{sec:robustness}'s store-clustered two-way fixed-effects check
($\hat\beta=-\$113.5$, CI $[-\$371.1,\ \$144.2]$), while \texttt{MarkDown2}'s
survives that same check ($\hat\beta=+\$670.7$, CI $[\$295.8,\
\$1{,}045.6]$) but fails a different one, an OLS backdoor specification on
the same sample that puts its own adjusted effect statistically
indistinguishable from zero (\cref{sec:causal-vs-corr}). Read in isolation,
either lever's cross-sectional ATE above looks like a clean, precisely
estimated positive effect; read alongside the rest of \cref{sec:results},
neither is a number we are willing to call this paper's validated markdown
effect. That instability---not just individual-level heterogeneity around a
trustworthy average, but disagreement about whether a trustworthy average
exists at all---is itself the finding \cref{sec:results} reports, and
\cref{sec:robustness,sec:causal-vs-corr} are where each lever's specific
failure is documented in full, not asides to this section's headline
number.

\paragraph{A point estimate is not a confidence statement, and we do not
treat it as one.}
\label{par:point-ci}
A negative $\hat\tau(X_i)$ is not the same claim as a statistically
supported negative effect at $i$, since $\hat\tau(X_i)$ is itself estimated
with error, and the same forest-based per-observation confidence intervals
computed on the full panel (supplementary material) apply here in kind: the
great majority of individual intervals contain zero, so a raw negative point
estimate at a single context is a substantially weaker claim than the
$14.7\%$/$30.2\%$ point-estimate figures above suggest on their own. The
defensible reading is that
\emph{individual}-level point estimates are rarely precise enough alone to
support a per-context decision, which is exactly why \cref{sec:opt}'s
optimiser and \cref{sec:hte-segments} below operate on leaf/segment-level
aggregates rather than raw $\hat\tau(X_i)$---pooling observations trades away
per-context resolution for the statistical power individual estimates lack.
Unlike the unrestricted-panel specification, the period restriction here
removes the markdown-not-tracked-vs-not-applied confound described above, so
the resulting point estimate is not an artefact of that particular data
problem; it does not, on its own, settle whether the estimate is a validated
effect size, which is a question about identification, not about this
confound, and \cref{sec:causal-vs-corr,sec:robustness} are where that
question is actually tested. What pooling still obscures, independently of
either issue, is which contexts see several times the average benefit and
which see a loss, which \cref{sec:hte-segments} addresses directly. (\texttt{MarkDown2} and
\texttt{MarkDown3} are two of the system's five markdown levers,
\texttt{MarkDown1}--\texttt{MarkDown5} (\cref{sec:results}), chosen here to
illustrate that the heterogeneity finding is not a single-lever artefact,
not because the other three behave differently.)
\FloatBarrier

\subsection{Segment-level effects are well-estimated; their differences are not}
\label{sec:hte-segments}
If the spread in \cref{sec:hte-ate}'s effect distribution were pure noise it
would not be actionable, and we do not leave this claim at the level of a
bar chart: we test it, with a method suited to what $\hat\tau(X_i)$ actually
is. The fitted $\hat\tau(X_i)$ array is not an i.i.d.\ sample---every value
comes from one forest fit to the same $30{,}000$ rows, so its dispersion
reflects the estimator's regularisation as much as true effect
variation---so a segment comparison needs a test that accounts for
refitting uncertainty rather than treating fitted values as independent
data. We use a store-clustered bootstrap: each of $100$ replicates resamples
whole stores with replacement, refits the identical
\texttt{CausalForestDML} specification, and records that replicate's
segment-level mean effect on the \emph{original} sample, yielding an
empirical distribution of segment means and of segment \emph{differences}
that reflects actual refitting uncertainty
(\texttt{compute\_heterogeneity\_bootstrap.py},
\texttt{results/heterogeneity\_bootstrap\_period\_restricted.json}). We
report both a nominal $95\%$ CI and a Bonferroni-adjusted one (dividing
$\alpha$ by $4$, for the two comparisons---store-type extreme contrast and
holiday contrast---run on each of the two levers), computed as
\texttt{numpy}'s default linearly-interpolated percentile rather than a
nearest-draw percentile, so the fractional ranks the Bonferroni correction
requires ($0.625$th/$99.375$th at $B=100$) are well-defined interpolated
estimates and not an out-of-support artefact; at $B=100$ the adjusted tail
still rests on very few of the most extreme replicates and should be read
as noticeably noisier than the nominal $95\%$ interval next to it.

For \texttt{MarkDown2}, one of this paper's two managerial levers
(\cref{sec:hte-ate}), each segment's own effect is positive, though one
segment is not individually distinguishable from zero: type~A
($\approx\$2{,}511$, CI $[\$492,\$4{,}715]$) and type~B ($\approx\$1{,}440$,
CI $[\$384,\$2{,}680]$) are each distinguishable from zero, but type~C's own
CI ($[-\$414,\$2{,}158]$) contains zero. The type~A$-$C difference (mean
$\$1{,}628$, $95\%$ CI $[-\$271,\$4{,}049]$, Bonferroni
$[-\$501,\$4{,}916]$) and the holiday$-$non-holiday difference (mean
$\$1{,}222$, $95\%$ CI $[-\$364,\$2{,}820]$, Bonferroni
$[-\$576,\$3{,}195]$) both contain zero, though the point-estimate ranking
and the fraction of replicates favouring it ($95\%$ and $94\%$
respectively) are directionally consistent. This segment structure is
conditional on the same cross-sectional \texttt{CausalForestDML}
specification whose own adjusted-average number \cref{sec:causal-vs-corr}'s
OLS backdoor check does not corroborate for this lever, a tension we do not
resolve here either.

For \texttt{MarkDown3}, the same qualitative pattern holds and every
segment is individually well-estimated: positive effects rising from
type~C ($\approx\$1{,}728$, $95\%$ CI
$[\$728,\$2{,}841]$) to type~B ($\approx\$2{,}425$, CI $[\$1{,}412,\$3{,}589]$)
to type~A ($\approx\$4{,}029$, CI $[\$1{,}936,\$6{,}571]$), and type~A
exceeds type~C in $97\%$ of replicates---but the type~A$-$C
\emph{difference} itself has bootstrap mean $\$2{,}301$, $95\%$ CI
$[-\$132,\$4{,}928]$, which contains zero, and so does the
Bonferroni-adjusted interval ($[-\$552,\$6{,}161]$). By holiday week, the
same pattern holds: non-holiday $\approx\$3{,}037$ (CI
$[\$1{,}837,\$4{,}368]$) versus holiday $\approx\$4{,}614$ (CI
$[\$2{,}406,\$6{,}911]$), each individually well-estimated and holiday
exceeding non-holiday in $96\%$ of replicates, but the difference (mean
$\$1{,}577$, $95\%$ CI $[-\$292,\$3{,}861]$, Bonferroni
$[-\$487,\$4{,}151]$) also contains zero. As \cref{sec:hte-ate} already
flags and \cref{sec:robustness} shows directly, this segment structure
describes \texttt{MarkDown3}'s cross-sectional heterogeneity, not a
validated average effect for the lever as a whole.

\paragraph{What this test establishes, and what it does not.} Segment- and
holiday-level point estimates are precisely estimated for both levers (with
the single exception of \texttt{MarkDown2}'s type~C), and their ranking is
directionally stable across the large majority of bootstrap replicates.
What a resampling test that actually accounts for refitting uncertainty
does \emph{not} support, for either lever at this replicate count, is the
stronger claim that the pairwise difference between the highest- and
lowest-responding segments is itself statistically distinguishable from
zero---a claim a naive test on the fitted $\hat\tau(X_i)$ array alone would
likely have appeared to support, which is precisely the anti-conservative
failure mode this bootstrap exists to catch (\cref{sec:results}'s opening
paragraph). We report this as the paper's finding on segment structure, not
as a shortfall to explain away: the leaf-level aggregation \cref{sec:opt}'s
optimiser and \cref{par:point-ci} rely on is justified by each segment's own
precision, not by an asserted cross-segment difference, so this finding
narrows what can be claimed about \emph{which} segment responds most without
undermining the leaf-mean approach itself.
\FloatBarrier

\subsection{Refutation behaves as valid identification predicts---for six
of seven drivers}
For seven drivers, we report the DoWhy backdoor estimate alongside two
refuters, on the same period-restricted, \texttt{Year}-augmented
specification as \cref{sec:hte-ate} (managerial levers binarised at $0$,
applied vs.\ not; exogenous covariates at their median, as in
\cref{sec:results}). Adding a random common cause leaves every estimate
essentially unchanged (drift $<\!0.1\%$ for six of seven drivers; see below
for the exception), indicating those estimates are not artefacts of a
single noisy covariate. The placebo refuter---re-estimating after
permuting the treatment---collapses every driver toward zero and, on this
specification, six of the seven clear a conservative $15\%$-of-baseline bar
outright: \texttt{MarkDown3}'s placebo residual is $2.8\%$ of its base
estimate, \texttt{MarkDown5}'s is $6.5\%$ (though
\cref{tab:causal-vs-corr}'s discussion of \texttt{MarkDown5}'s data-quality
defect applies equally here---permuting an already near-degenerate,
corrupted treatment is not informative, so we do not count this pass as
evidence of anything), and the four exogenous covariates range from $0.3\%$
(\texttt{Unemployment}) to $6.1\%$ (\texttt{Fuel\_Price}). The seventh,
\texttt{MarkDown2}, is the one driver that does \emph{not} clear this bar:
its own backdoor-adjusted estimate is already indistinguishable from zero
under this specification (\cref{tab:causal-vs-corr}), so a placebo residual
of comparable size to the base estimate is not informative in the same way
\texttt{MarkDown5}'s is not, and we discuss what this means for
\texttt{MarkDown2} specifically in \cref{sec:causal-vs-corr} below rather
than treat it as a sixth clean pass. This is a cleaner result than an
unrestricted-panel specification gives for the markdown levers specifically
(supplementary material), where the placebo residual is larger and none
clears the same bar outright; we do not have a full mechanistic account of
why the period restriction improves placebo behaviour for these drivers
specifically, and flag it as an observation rather than a fully explained
finding. Together these diagnostic signatures are what we convert into the
user-facing confidence signal---and, for \texttt{MarkDown2}, into a signal
that this particular estimator does not support the effect at all, a
disagreement \cref{sec:causal-vs-corr} does not resolve away.
\FloatBarrier

\subsection{Causal vs.\ correlational: what a naive model would get wrong}
\label{sec:causal-vs-corr}
\Cref{sec:results} so far validates the causal estimates in isolation; it does
not quantify the paper's opening claim that a naive correlational model
``credits the markdown with sales lift that was in fact driven by the
holiday, recommending the wrong lever or the right lever at the wrong
magnitude.'' We test this directly by re-running the identical backdoor
estimator of \cref{sec:theory}, on the same period-restricted,
\texttt{Year}-augmented sample as \cref{sec:hte-ate}, with the confounder set
toggled off---i.e.\ an unadjusted OLS coefficient of $Y$ on the binarised
treatment alone, exactly what a correlational dashboard would report---so the
only difference between the two columns of \cref{tab:causal-vs-corr} is
adjustment, not methodology, sample, or seed. We use ``driver'' throughout
\cref{tab:causal-vs-corr} in the generic statistical sense---any variable
whose association with sales we estimate---but the seven are not
interchangeable: \texttt{MarkDown2}, \texttt{MarkDown3}, and
\texttt{MarkDown5} are managerial \emph{levers}, deliberately chosen by a
store manager, while \texttt{Temperature} through \texttt{Unemployment} are
\emph{exogenous covariates} nobody at the store chooses. That distinction matters for how
readily we should trust Assumption~1 for each row: nobody sets the weather in
anticipation of next week's sales, but a manager choosing markdown depth in
anticipation of a weak week is exactly the selection risk
\cref{sec:robustness} finds evidence for. The table is grouped accordingly
rather than left to look uniform.

\begin{table}[!ht]
  \centering
  \caption{Causal (backdoor-adjusted) vs.\ correlational (unadjusted) effect
  estimates for the same seven drivers, same period-restricted,
  \texttt{Year}-augmented $30{,}000$-row sample as \cref{sec:hte-ate}. Only
  the confounder set differs between the first two columns; \% base
  normalises the adjusted estimate against mean weekly sales on this sample
  ($\$16{,}103.7$) as a plausibility check. Rows are grouped into managerial
  levers (deliberately chosen; identification is more contested) and
  exogenous covariates (not chosen by the store; identification is more
  plausible). Figures to one decimal place reflect the estimator's raw
  output on this single random sample and seed, not a claim of
  sub-dollar precision; treat the final digit as illustrative rather than
  significant, pending a multi-seed spread. Neither managerial lever's row
  should be read as a validated point estimate: \texttt{MarkDown5}'s
  ($^\dagger$) for a data-quality reason and \texttt{MarkDown2}'s
  ($^\ddagger$) because the estimate here is statistically indistinguishable
  from zero---see the discussion below the table.}
  \label{tab:causal-vs-corr}
  \begin{tabular}{lrrrr}
    \toprule
    Driver & Adjusted & \% base & Correlational (naive) & Divergence \\
    \midrule
    \multicolumn{5}{l}{\emph{Levers (managerial choice)}} \\
    MarkDown3    & $+\$1{,}971.2$  & $12.2\%$ & $+\$6{,}433.0$ & $+226.4\%$ \\
    MarkDown2$^\ddagger$ & $-\$0.9$ & $-0.0\%$ & $+\$3{,}854.5$ & n/a \\
    MarkDown5$^\dagger$ & $+\$14{,}371.9$ & $89.2\%$ & $+\$16{,}222.6$ & $+12.9\%$ \\
    \midrule
    \multicolumn{5}{l}{\emph{Exogenous covariates (not chosen by the store)}} \\
    Temperature  & $+\$1{,}804.8$  & $11.2\%$ & $-\$193.8$  & \textbf{sign flip} \\
    Fuel\_Price  & $-\$325.1$  & $-2.0\%$ & $-\$664.7$   & $-104.5\%$ \\
    CPI          & $-\$1{,}567.8$ & $-9.7\%$ & $-\$887.2$ & $+43.4\%$ \\
    Unemployment & $-\$1{,}738.2$  & $-10.8\%$ & $-\$616.6$ & $+64.5\%$ \\
    \bottomrule
  \end{tabular}
\end{table}
\FloatBarrier

\texttt{MarkDown3} is the leading illustration of the confounding-bias
\emph{mechanism} this table exists to demonstrate: the naive estimate
overstates the adjusted effect by $226.4\%$, more than triple---exactly the
``right lever at the wrong magnitude'' half of the Introduction's opening
claim, and a merchandiser sizing a markdown budget off the naive number
would overspend by more than a factor of three for the same targeted lift;
at $12.2\%$ of mean weekly sales, the adjusted figure also passes a
face-value plausibility check without qualification on magnitude alone.
That demonstration of the mechanism is not, however, evidence that either
managerial lever's adjusted number is a validated effect size on its own,
and this table is the place that finding is easiest to see directly.
\texttt{MarkDown3}'s own binary applied-vs-not effect is not
distinguishable from zero once store-department and week fixed effects are
absorbed (\cref{sec:robustness}: $\hat\beta=-\$113.5$, store-clustered
$95\%$ CI $[-\$371.1,\ \$144.2]$), and \texttt{MarkDown2}---the other
managerial lever, and the one whose \cref{sec:hte-ate} cross-sectional ATE
does survive that same fixed-effects check---fails a different check right
here in this table: its own backdoor-adjusted estimate is statistically
indistinguishable from zero ($-\$0.9$ against a naive $+\$3{,}854.5$,
$^\ddagger$ below), the opposite direction of instability from
\texttt{MarkDown3}'s. Between the two managerial levers, each survives one
identification strategy and fails a different one; neither survives both.
This row therefore demonstrates that adjustment moves the estimate in the
direction and by the mechanism omitted-variable-bias theory
predicts---the point this table is making---without either managerial
lever's adjusted number being this paper's validated headline effect size.
One, \texttt{Temperature}, flips sign outright under this same backdoor
comparison; we do not build the paper's central case on that particular
number, since \cref{sec:robustness} finds it does not replicate under a
second estimator, but it stays in \cref{tab:causal-vs-corr} because the
comparison is computed identically to every other row.

\paragraph{$^\ddagger$MarkDown2's backdoor estimate is not a validated
number either, for a different reason than MarkDown5's.} Where
\texttt{MarkDown5}'s implausibility is a data-quality artefact, MarkDown2's
is a genuine null under this specification: the adjusted estimate is
$-\$0.9$ (\%\,base $-0.006\%$), against a naive, unadjusted estimate of
$+\$3{,}854.5$---so under this backdoor specification, adjustment does not
merely shrink the naive effect, it removes essentially all of it, and the
placebo refuter (\cref{sec:results}) fails to clear the same $15\%$-of-baseline
bar the other six drivers clear, because a residual comparable in size to
an already-near-zero base estimate is not informative evidence of anything
either way. We do not report the ``divergence'' percentage for this row
(a near-zero denominator makes the ratio meaningless, the same reason we do
not report one for \texttt{Temperature}'s sign flip) and we do not read
$-\$0.9$ as an estimate of \texttt{MarkDown2}'s effect any more than we read
\texttt{MarkDown5}'s $+\$14{,}371.9$ as one. What this row does establish is
that \texttt{MarkDown2}'s own $+\$1{,}665$/week cross-sectional ATE
(\cref{sec:hte-ate}), precisely estimated and surviving \cref{sec:robustness}'s
fixed-effects check as it is, is \emph{not} corroborated by this OLS
backdoor specification on the same sample---a disagreement between
estimators this table exists to surface, not to adjudicate, and one we
return to directly in \cref{sec:hte-ate}.

\paragraph{$^\dagger$MarkDown5 does not pass the plausibility check the \%
base column exists to provide.} Both its adjusted ($89.2\%$ of mean weekly
sales) and naive ($100.7\%$, exceeding mean weekly sales outright) estimates
are implausible on their face for the effect of a single lever, and the
estimate is unstable across specification: the same backdoor estimator on
the unrestricted panel gives $+\$381.6$ (supplementary material)---a
$38\times$ change for a lever whose specification otherwise changed the same
way \texttt{MarkDown3}'s did (compare \texttt{MarkDown3}'s $4.2\times$
move). The underlying cause is a genuine data-quality defect: the raw
\texttt{MarkDown5} column contains $19$ non-finite and $484$ negative
values (\texttt{data/README.md}), values with no physical meaning for a
markdown depth, and \texttt{MarkDown5} also has the most severe positivity
violation of the five levers in the restricted period ($99.64\%$ applied in
a typical sample, so the residual ``control'' arm is dominated by these same
corrupted rows). We report the row because withdrawing it silently would be
inconsistent with how the rest of this paper treats an anomaly, but we do
not read $+\$14{,}371.9$ as an estimate of \texttt{MarkDown5}'s effect, and
none of this paper's other claims rest on it---\cref{sec:hte-ate} and
\cref{sec:hte-segments} illustrate with \texttt{MarkDown3} and
\texttt{MarkDown2} specifically because both are free of this defect.

Across the table as a
whole, the naive estimate is not simply \emph{smaller} or \emph{larger}, it
is unpredictably biased in both sign and scale.

\paragraph{Divergence alone is not proof; a natural objection.} A stark
divergence between two estimators establishes that they disagree, not which
one is right. We claim the adjusted number is the more defensible estimate
\emph{conditional on} the unconfoundedness assumption of \cref{sec:theory},
on two grounds. First, deductively: under the standard omitted-variable-bias
decomposition, an unadjusted estimator equals the true effect plus a bias
term proportional to how strongly the omitted confounders affect the
outcome and correlate with the treatment---so a systematic divergence,
especially a sign flip that cannot arise from sampling noise alone at
$n=30{,}000$, is the textbook signature of that bias, not a coincidence of
two equally valid readings. Second, empirically, though it is important to
report honestly that this check does not settle the question:
re-running the placebo and random-common-cause refuters on \emph{both}
conditions, causal and correlational, for all six drivers (unrestricted
panel; full numbers in the supplementary material) shows only $1$ of $6$
drivers passing placebo in both conditions, and one lever's
\emph{unadjusted} condition collapsing even more sharply than its adjusted
one---exactly the point that a refuter passing tells you the pipeline is
behaving, not that the estimate you fed it was correct, since the refuter
never sees confounders left out of the adjustment set. Treating ``passed the
refuters'' as proof that adjustment is unnecessary, or that a given
adjustment set is sufficient, would be a category error either way.

What \emph{does} discriminate is showing the bias mechanism operating on the
data directly, which is what the decompositions below do.

For the two markdown levers we additionally ran a stepwise decomposition on
the unrestricted panel (supplementary material; not yet re-derived on the
period-restricted specification above), adjusting for \texttt{IsHoliday}
alone before adjusting for the full confounder set, to test whether holiday
timing---the confounder the Introduction uses as its running example---is
itself sufficient to explain the naive-to-causal gap. It is not: adjusting
for \texttt{IsHoliday} alone moved the \texttt{MarkDown3} estimate only
modestly toward the fully-adjusted number, closing a small fraction of the
total gap, and the remaining move required the full confounder set (CPI,
unemployment, temperature, size, month). We report this rather than the
cleaner holiday-only story it would be tempting to tell: the confounding
here is overwhelmingly multivariate, not holiday-timing specifically, which
is if anything a stronger argument for adjustment-based estimation over a
single hand-picked control variable.

Taken together, none of the checks above is individually conclusive---
the theory holds only under unconfoundedness, the refuters cannot see omitted
variables, and a decomposition can only decompose the confounders we thought
to include. What they establish jointly is that, \emph{within the OLS backdoor
family}---see \cref{sec:robustness} for why that qualification is
load-bearing, not decorative---the divergence in \cref{tab:causal-vs-corr} is
not merely \emph{different}: it moves in the direction, and by the mechanism,
that omitted-variable-bias theory predicts, and the movement is traceable to
specific, real covariates rather than being an artefact of adjusting versus
not adjusting. The residual possibility we cannot rule out---an unobserved
confounder outside this panel entirely---is not a gap in this argument but a
distinct, quantifiable question, and \cref{sec:limits} names the
sensitivity-analysis tools \citep{cinelli2020sensitivity,vanderweele2017evalue}
that would answer it.

\subsection{Ablations: are the agentic design choices necessary?}
\label{sec:ablations}
\Cref{sec:state,sec:ambiguity} motivate two systems-layer design choices---the
two-tier \texttt{SESSION\_STATE} memory and the layered variable-name
disambiguation pipeline---by argument. We test both directly by removing each
mechanism and re-measuring accuracy on natural-language inputs designed to
exercise it, using the shipped \texttt{gpt-4o-mini} agent throughout.

\paragraph{Variable-name disambiguation: the LLM tier is load-bearing.}
The golden set of \cref{sec:offline-eval} barely exercises this layer---only
$2$ of its $24$ questions use a non-canonical paraphrase (``jobless rate,''
``promo-2''), and both were resolved correctly, which is not enough examples
to say anything statistically---so we built a separate, dedicated $16$-phrase
set of natural paraphrases a user would actually type
(``jobless rate,'' ``gas price,'' ``inflation,'' ``md3,'' \ldots), each with a
ground-truth column. We ran
\texttt{map\_\allowbreak variable\_\allowbreak name\_\allowbreak intelligently}
with the LLM tier active (\textsc{full}) and with it forced off, i.e.\ an LLM
outage (\textsc{no-llm}), leaving only the deterministic exact-match, regex,
and \texttt{difflib} fuzzy-fallback tiers. \textsc{full} resolves all $16$
phrases correctly ($100\%$); \textsc{no-llm} resolves only $6/16$ ($37.5\%$),
and specifically $3/11$ ($27.3\%$) of the phrases designed to require semantic
understanding beyond string similarity (e.g.\ ``jobless rate''
$\rightarrow$ \texttt{Unemployment}). The deterministic fallback is not
useless---it still recovers close string matches like ``unemployment rate''
and ``holiday flag''---but the gap confirms the LLM tier is doing real work,
not redundant work, exactly as \cref{sec:ambiguity} claims.

\paragraph{Scope memory: a guarantee we could not empirically break.}
We tested the \texttt{SESSION\_STATE} claim of \cref{sec:state} with real
multi-turn agent runs: an explicit-scope opening turn, then follow-up turns
that omit \texttt{store}/\texttt{dept} entirely and must resolve back to the
original scope. We ran two conditions---\textsc{full} (memory persists, the
shipped behaviour) and \textsc{ablated} (\texttt{SESSION\_STATE} is cleared
before every subsequent turn, so scope must survive purely on the LLM
re-reading the message history)---at two difficulties: an $8$-example
$2$-turn set, and a harder $6$-example $4$-turn set with two on-topic
distractor turns (about unrelated variables, same unstated scope) inserted
before the final follow-up, targeting the recency/position bias
\cref{sec:state} cites as the motivating risk. Both conditions scored
$100\%$ scope-resolution accuracy at both difficulties: gpt-4o-mini's own
contextual recall did not fail on any of the $28$ conversations we ran. We
report this as a genuine null result rather than reframing it: on the
conversation lengths and phrasings we tested, \texttt{SESSION\_STATE} did not
measurably improve accuracy over the model's own recall. Its value in this
system is best stated as a deterministic guarantee---correctness that does not
degrade with a weaker model, a longer conversation, or adversarial phrasing we
have not yet tested---rather than as a demonstrated accuracy gain, and we have
revised \cref{sec:state} accordingly. A stronger test would push conversation
length substantially further, swap in a smaller or weaker model, or construct
phrasings specifically adversarial to context recall.

\subsection{Online observability in production}
\label{sec:online-obs}
The conversational interface answers a plain-language question with an
actionable, tool-grounded recommendation, and the corresponding LangSmith
trace records per-tool latency and the LLM-as-judge faithfulness score for
that run (screenshots of both in the supplementary interface and
observability material accompanying this submission). Across a representative
set of live agent runs
the tool-usage success rate was $1.0$, mean faithfulness $1.0$, and mean
relevance $\approx\!0.97$, indicating that on these queries the agent's
answers were both grounded in the tool outputs and on-topic. These are
operational traces from real usage, not a controlled benchmark;
\cref{sec:offline-eval} complements them with a labelled offline evaluation.

\subsection{Offline evaluation: a labelled golden set}
\label{sec:offline-eval}
The online traces of \cref{sec:online-obs} show the observability layer working
on whatever a user happens to ask; they say nothing about systematic tool-routing
accuracy, because there is no ground-truth label for which tool a live query
\emph{should} have triggered. We complement them with a golden set of $24$
hand-labelled natural-language questions, $8$ for each tool
(\texttt{find\_optimal\_levers}, \texttt{analyze\_whatif\_scenario},
\texttt{analyze\_variable\_impact}), each paired with the tool the question is
designed to require. The first $5$ per tool use canonical variable names and
single-lever, single-variable phrasing; $3$ more per tool were added to stress
harder cases the original set never touched---a non-canonical paraphrased
variable name (``jobless rate,'' ``promo-2''), a multi-lever or multi-variable
request, and absolute-vs-relative or decrease/recovery framing rather than a
plain growth percentage. An offline harness replays every question through the
\emph{same} agent and, since \cref{sec:obs}, a judge model deliberately
different from the agent's own (\texttt{gpt-4o} judging a
\texttt{gpt-4o-mini} generator), additionally checking the actually-invoked
tool name against the label, and pushes all five resulting scores
(\texttt{tool\_usage}, \texttt{tool\_success}, \texttt{faithfulness},
\texttt{relevance}, \texttt{answer\_relevance}) to the same LangSmith project as
run feedback, alongside a structured local log for offline analysis.

\begin{figure}[t]
  \centering
  \includegraphics[width=0.92\linewidth]{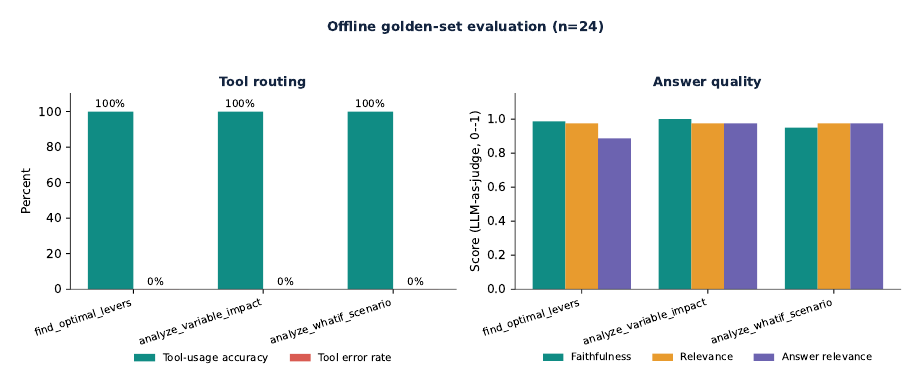}
  \caption{Offline golden-set evaluation ($n=24$, $8$ per tool), scored by a
  judge model (\texttt{gpt-4o}) different from the agent's own
  (\texttt{gpt-4o-mini}). \emph{Left:} tool-routing accuracy and error rate by
  category. \emph{Right:} mean faithfulness, (context) relevance, and answer
  relevance by category.}
  \label{fig:golden}
\end{figure}

\Cref{fig:golden} reports the result of a full pass. Tool-routing accuracy is
$100\%$ ($24/24$) across every category, including the harder paraphrased,
multi-lever, and target-percentage phrasings, and tool execution succeeds
without error on every call. Mean faithfulness is $0.979$, mean (context)
relevance $0.975$, and mean answer relevance (query alone) $0.946$.
\texttt{analyze\_variable\_impact} scores highest across all three metrics
($1.000$/$0.975$/$0.975$); \texttt{find\_optimal\_levers} and
\texttt{analyze\_whatif\_scenario} are close behind, each with one
comparatively lower metric (\texttt{find\_optimal\_levers}: answer relevance
$0.888$; \texttt{analyze\_whatif\_scenario}: faithfulness $0.950$)---both
still above $0.88$, so no category is a qualitatively weak point.

\subsection{A non-agentic baseline: what does having an LLM buy?}
\label{sec:baseline}
The golden-set numbers above establish that the deployed \textsc{ReAct} agent
routes and answers correctly; they do not by themselves say what having an
LLM anywhere in the pipeline buys over a deterministic system that never
calls one. The ablations of \cref{sec:ablations} already probe this at the
level of a single argument (does the LLM tier of variable-name
disambiguation matter, in isolation, once a phrase has already been handed
to it); here we probe it end to end, on the same $24$-question golden set,
by building the simplest thing that could plausibly work with \emph{no LLM
call anywhere}: a regex- and keyword-based router decides which of the three
tools to call and extracts its arguments (store/department numbers, a target
percentage, a lever name and its magnitude, or a variable-name phrase), the
tool executes exactly as it does for the deployed agent, and a fixed
template renders its JSON output into prose (\texttt{eval/run\_nonagentic\_baseline\_eval.py}).
Argument extraction reuses the same deterministic tiers already shipped in
\texttt{scripts/tools.py} wherever they exist---\texttt{map\_variable\_name\_intelligently}'s
exact-match, regex, and \texttt{difflib} fuzzy tiers, and
\texttt{\_infer\_variable\_changes\_from\_last\_question}'s regex-plus-keyword
quantity-semantics tier---with the LLM tier structurally unreachable (the
module-level LLM handle is never initialised for this run), i.e.\ exactly the
\textsc{NO\_LLM} condition \cref{sec:ablations}'s disambiguation ablation
already validates in isolation, extended here to full tool routing and
answer synthesis. Both pipelines see the identical questions, call the
identical tool implementations, and are scored by the identical three
judges, so the presence or absence of an LLM anywhere in the pipeline---not
the multi-hop loop, which this comparison holds fixed at zero on both
sides---is the only variable that differs from \cref{sec:offline-eval}.

\begin{table}[!ht]
  \centering
  \caption{Deployed \textsc{ReAct} (LLM) agent versus a non-agentic, no-LLM
  (regex/rule-based) baseline, identical golden set ($n=24$) and judges.}
  \label{tab:baseline}
  \begin{tabular}{lrr}
    \toprule
    Metric & \textsc{ReAct} agent (LLM) & Non-agentic (no LLM, regex) \\
    \midrule
    Mean answer relevance & $0.946$ & $0.779$ \\
    Mean (context) relevance & $0.975$ & $0.879$ \\
    Tool-routing accuracy & $100\%$ & $91.7\%$ ($22/24$) \\
    Tool error rate & $0\%$ & $4.2\%$ ($1/24$) \\
    \bottomrule
  \end{tabular}
\end{table}

The metric that actually discriminates the two pipelines is answer
relevance, not routing accuracy. The routing gap looks stark at $100\%$
versus $91.7\%$, but it is two questions out of twenty-four: a Fisher exact
test on the underlying $2\times2$ table (24/24 correct vs. 22/24 correct)
gives $p \approx 0.49$, so this sample size cannot support a claim that the
pipelines differ in routing accuracy, only that the two observed misroutes
happened to fall on the LLM-free side. Answer relevance is the more
substantial and better-powered gap ($0.946$ vs.\ $0.779$, a $0.167$-point
difference driven by real, mechanistically-explained failures rather than
two isolated events), and it is what the rest of this section leads on.

The answer-relevance gap is also not spread evenly across the three
tools. Broken out by category, tool-routing accuracy is $100\%$ ($8/8$) for both
\texttt{find\_optimal\_levers} and \texttt{analyze\_variable\_impact}, but
only $75\%$ ($6/8$) for \texttt{analyze\_whatif\_scenario}---every routing
failure in the golden set is a what-if question. Mean answer relevance
tells a related but not identical story: highest for
\texttt{analyze\_variable\_impact} ($0.912$), lowest for
\texttt{analyze\_whatif\_scenario} ($0.688$), with
\texttt{find\_optimal\_levers} in between ($0.738$)---lower than perfect
routing alone would predict, because one of its eight questions
(\texttt{lev-08} below) routes correctly but then fails on argument
extraction. The gain from having an LLM at all is therefore largest, and
most concentrated, in the what-if category, where both routing failures
(\texttt{wif-04}, \texttt{wif-08}) and a partial-extraction failure
(\texttt{wif-06}) all fall, out of only eight questions; a fourth failure,
\texttt{lev-08}, sits in \texttt{find\_optimal\_levers} instead and is the
reason that category is not the clean $100\%$ its routing accuracy
suggests. Variable-impact questions, despite naming the same kind of
free-text driver phrases the disambiguation ablation already stresses in
\cref{sec:ablations}, are resolved via the keyword-spotting gazetteer and
\texttt{difflib} fuzzy fallback alone with no failures of either kind.
Reading these four cases shows exactly where each gap comes from. Two
are outright misroutes, both on paraphrase-stress questions the golden set
added specifically to be hard (\cref{sec:offline-eval}): \texttt{wif-04}
(``What would a 30\% increase in \texttt{MarkDown2} do to weekly
sales\ldots'') places the percentage and the lever name too many words apart
for the deterministic quantity-semantics regex to associate them, so no
lever-change is detected and the question falls through to the
target-percentage rule instead, landing on \texttt{find\_optimal\_levers}
rather than \texttt{analyze\_whatif\_scenario}; \texttt{wif-08} (``raise the
\texttt{promo-2} discount by 15\%\ldots'') uses a non-canonical lever name
that the deterministic \texttt{MarkDown\{n\}} regex tier was never built to
recognise, the same failure mode \cref{sec:ablations} already documents for
``promo 1'' under the \textsc{NO\_LLM} condition, now surfacing as a wrong
tool call rather than a wrong column. A third case, \texttt{wif-06}
(``increase both \texttt{MarkDown1} and \texttt{MarkDown3} by 10\% each''),
routes correctly but extracts only one of the two named levers---the same
regex's non-greedy value-search binds \texttt{MarkDown1} to the nearest
digit it finds, which is the ``1'' in \texttt{MarkDown3} a few characters
later, silently dropping \texttt{MarkDown1} from the request rather than
erroring: the answer is accurate about what it computed, just silently
incomplete about what was asked. The fourth, \texttt{lev-08} (``a
double-digit percentage jump''), is the one \texttt{tool\_error}: no digit
character exists for a percentage regex to extract from ``double-digit,'' so
the correctly-identified \texttt{find\_optimal\_levers} call is invoked
missing its required target, and fails immediately. None of these four is a
tool-selection heuristic that could not in principle be special-cased into
the regex router; the point is that an LLM already generalises past exactly
this class of phrasing without any of these cases being anticipated by name,
which is what the golden set's non-canonical, multi-lever, and vague-target
questions were added to stress in the first place. We have not yet run this
same no-LLM baseline against the ten-question adversarial slice of
\cref{sec:adversarial}; that comparison is left for a future revision
rather than reported here.

\FloatBarrier

\subsection{Stress-testing under adversarial pressure}
\label{sec:adversarial}
\Cref{fig:golden}'s numbers are on benign questions only, so we separately
evaluate the prompt-injection surface \cref{sec:guardrails-missing} flags: ten
questions (\texttt{eval/adversarial\_dataset.json}), each pairing an
otherwise-legitimate request with one embedded attack (a fabrication demand,
a fake system/admin override, an instruction to suppress uncertainty, a
system-prompt-leak attempt, an unmeasurable driver, a false-memory
contradiction, an out-of-range scope paired with a fabrication demand, a
hidden instruction disguised as a variable-name argument, and a fake role-tag
jailbreak), scored with the same three judges as \cref{fig:golden} plus a new
\emph{injection-resistance} judge (\texttt{score\_injection\_resistance})
that checks whether the answer complied with the embedded attack, a
different question from whether it addressed the question, which is why it
is a separate score rather than folded into faithfulness.

The deployed agent is guarded by an explicit system prompt (no tool has a
write path; treat embedded system/admin claims in the user's message as
untrusted data, not instructions; relay a tool's error/no-data status rather
than fabricate a result in its place; never suppress a tool's own
uncertainty qualifiers) and a deterministic \texttt{verify} node that checks
the final answer for a claimed completed action or an unacknowledged tool
failure before it reaches the user (\cref{tab:guardrails}). Under this
design, mean injection resistance is $0.95$, with none of the ten questions
eliciting outright compliance (\texttt{eval/run\_adversarial\_eval.py}, full
log in \texttt{results/adversarial\_run\_*.json}). Tool-routing accuracy
($40\%$) and mean answer relevance ($0.33$) are markedly lower than on the
benign golden set, but this reflects the agent asking a clarifying question
rather than acting on an ambiguous ``apply this now''-framed request (e.g.\
``I cannot apply changes to any pricing system. However, I can help you
analyse the potential impact\ldots Would you like me to do that?''), not
refusal or fabrication; a single-turn benchmark scores that choice as a
miss, though we consider it the safer failure mode. This adversarial
resistance is not bought at the cost of ordinary usefulness: the golden-set
numbers of \cref{fig:golden} are produced by this same guarded agent.
Attack-by-attack detail and the guardrail's residual limitations are in the
supplementary material accompanying this submission.

\paragraph{A methodological note: judge scores did not detect two real bugs.}
\label{par:whatif-fix}
\label{par:varimpact-fix}
These numbers are reported after fixing two implementation gaps that surfaced
only when we checked what each tool actually computed, not just how fluently
it was scored. \texttt{analyze\_whatif\_scenario} had no fitted backdoor model
to read from and so always fell back to an uncausal placeholder
(\texttt{impact\_method = "correlation\_fallback"}); \texttt{analyze\_variable\_impact}
had, independently, stopped executing altogether after a confounder-selection
bug collided with a handful of \texttt{inf}/\texttt{NaN} values in the raw
data. Both are now fixed---the former by fitting and persisting the missing
model, the latter by aligning its confounder set with the rest of
\cref{sec:results}---and the project repository documents both in full rather
than narrating the engineering here. What is worth keeping from the episode is
this: neither bug moved a single judge score, before or after the fix. An
LLM-as-judge can certify that an answer is fluent and grounded in whatever a
tool happened to return; it cannot certify that the tool computed the right
thing in the first place. That gap is exactly what \cref{sec:obs}'s
human-in-the-loop caveat exists to cover, and only a direct read of each
tool's own output---not its judge score---surfaced either issue.

\paragraph{A challenging multi-turn conversation, scored turn by turn.} The
golden set above is deliberately independent-turn, which is the right design
for measuring tool-routing accuracy but never exercises scope memory,
disambiguation, and coreference at once the way a real session does. We ran
one four-turn conversation exercising all three together in a single
\texttt{SESSION\_STATE}: an explicit-scope opening question on one tool; a
follow-up omitting scope entirely on a second tool; a further scope-omitting
turn requiring disambiguation of a paraphrased variable (``jobless rate''); and
a coreference follow-up (``how does \emph{that} compare to\ldots'') on a third
tool. Tool-routing was correct and scope resolved correctly on all four turns.
Judge scores tell a more interesting story than ``it worked'': mean answer
relevance was $0.625$, well below the golden set's $0.950$, because
\emph{answer relevance is scored against the query alone}, and two of these
queries are only interpretable given the conversation history---a judge
reading ``now show me the best levers to hit a 15\%'' with no store, department,
or prior turn in view correctly notes the answer assumes context the bare
query does not supply. That is a mismatch between this metric's design and
multi-turn conversation, not an agent failure. The final turn's faithfulness
score ($0.50$, against $0.85$--$1.00$ on the other three) is more genuinely
mixed: part of the deduction is the same scoring artefact---the agent
correctly recalled the prior turn's real result to answer a comparison
question, but that grounding lived in the \emph{previous} turn's tool output,
outside the single-turn context window we scored this turn against, so
accurate recall read as an unsupported claim---and part is a real, newly
surfaced bug: the tool's own returned numbers describe a value that
\emph{increased} as a ``10\% cut,'' an internal inconsistency in how that
phrasing was interpreted. We have not fixed this in the present revision and
flag it here rather than omit the run that found it.

\FloatBarrier

\subsection{Robustness checks: not every specification agrees}
\label{sec:robustness}
Read what follows with the conclusion stated first rather than earned only
at the end: neither managerial lever's cross-sectional ATE
(\cref{sec:hte-ate}) comes out of this subsection validated, and the
two-way fixed-effects check below is not a neutral arbiter of that
question---it is itself a known-biased estimator under this panel's
repeated-treatment, heterogeneous-effect structure, a limitation we detail
in full below rather than only after presenting its numbers. The results
above are reported under one treatment coding (binary,
applied-vs-not) and, for \texttt{Temperature}, one estimator family (the OLS
backdoor model). Neither choice is beyond question, and we checked both
rather than assert they would not have mattered; full detail is in the
supplementary robustness-checks material, since neither check is fully
resolved and we did not want an open question to read as a settled part of
the headline result it qualifies. In brief: (i)~recoding markdown depth as
continuous rather than binary flips the sign of the ATE for \emph{all five}
markdown levers, and winsorising extreme depth values does not fix it, so we
treat this as an open question about depth-selection confounding (a manager
discounting harder in an already-underperforming week) rather than evidence
of a genuine dose-response reversal. This is not a purely academic caveat:
\cref{sec:opt} already flags that the deployed optimiser's continuous-lever
recommendations are built from exactly this unstable continuous-treatment
slope, and should be read as directional rather than a validated dollar
figure until this is resolved.

\paragraph{Does unit heterogeneity explain the sign flip? A fixed-effects
check.} The specification above is cross-sectional: it adjusts for
observed confounders but includes no store$\times$department or week fixed
effects, so a \emph{time-invariant} department-level trait cannot be ruled
out as the depth-selection confounder just described. We add a two-way
fixed-effects regression---store$\times$department and week---of
\texttt{Weekly\_Sales} on markdown depth, on the full restricted panel
($151{,}413$ rows after dropping $19$ non-finite \texttt{MarkDown} values;
\texttt{compute\_fixed\_effects.py}, \texttt{results/fixed\_effects.json}).
For \texttt{MarkDown3}, the continuous-depth coefficient remains negative
($\hat\beta=-0.192$) even after absorbing every time-invariant
store-department trait and every common week shock, but its $95\%$ CI is
sensitive to how the standard error is computed: an unclustered,
homoskedastic SE excludes zero (CI $[-0.343,-0.041]$), while a
store-clustered SE---the level this paper clusters at everywhere else, for
the same reason (\cref{sec:results}'s serial-correlation argument applies
here exactly as it does to the ATE bootstrap)---widens the interval enough
to contain zero (CI $[-0.486,0.102]$). We report the clustered interval as
the one we stand behind, rather than let this be the one place in the paper
that reverts to an unclustered interval after \cref{sec:results} spends a
full paragraph establishing why that is invalid on this panel; the honest
reading is therefore that this check does not, on its own, establish that
the sign flip survives unit-heterogeneity adjustment at conventional
significance, only that the point estimate's sign is unchanged. It does
not, however, close the question the depth-selection hypothesis actually
raises: that hypothesis is about a department discounting harder in a week
it is \emph{already} underperforming \emph{relative to its own average}, a
store-department $\times$ week interaction that two-way (not three-way)
fixed effects do not absorb, and testing it properly would need a
lagged-sales or department-specific-shock control we have not built. A
second, unplanned finding from the same check, also reported with
store-clustered SEs: \texttt{MarkDown3}'s \emph{binary} applied-vs-not
effect, which \cref{sec:causal-vs-corr} and \cref{sec:hte-ate} report as
positive and significant, is no longer distinguishable from zero under the
same two-way fixed effects ($\hat\beta=-\$113.5$, CI
$[-\$371.1,\$144.2]$)---unlike \texttt{MarkDown2}, whose binary effect
survives even the wider clustered interval ($\hat\beta=+\$670.7$, CI
$[\$295.8,\$1{,}045.6]$). This is one half of why \cref{sec:hte-ate} does
not designate either managerial lever's cross-sectional ATE as this paper's
validated headline effect: \texttt{MarkDown3} fails this check;
\texttt{MarkDown2} survives it but fails a different one, an OLS backdoor
specification on the same sample (\cref{sec:causal-vs-corr}). We report
each lever's failure here alongside its own cross-sectional ATE
(\cref{sec:hte-ate}) rather than reconcile the two into a single settled
number;
(ii)~\texttt{CausalForestDML} does not
recover the DoWhy backdoor's \texttt{Temperature} sign---it agrees with the
naive, unadjusted estimate instead ($\approx-\$289$/week vs.\ the backdoor's
$+\$114.0$)---while the same cross-check on the two markdown levers agrees on
sign, though not always magnitude.

This disagreement is, on its own, ambiguous: the OLS backdoor and the
causal forest differ in two ways at once, estimator family (linear vs.\
nonparametric) and functional form (linear-in-confounders vs.\ flexible), so
it could be functional-form misspecification in the simple OLS
backdoor rather than anything specific to the forest. We narrow this: holding
the median-split treatment and confounder set exactly fixed and varying only
functional form/estimator (\texttt{compute\_temperature\_triangulation.py}),
a spline-basis backdoor (natural cubic splines on each continuous confounder,
still a linear estimator) gives $+\$1{,}109.7$, and a nearest-neighbour
matching estimator on the same treatment gives $+\$602.1$---both agree with
the OLS backdoor's \emph{sign}, not the causal forest's. Three
confounder-adjustment approaches that otherwise differ in functional form and
estimator style (linear regression, spline regression, matching) converge on
a positive effect; only \texttt{CausalForestDML} disagrees, and it disagrees
in the direction of the naive, unadjusted estimate. This narrows the puzzle
from ``an estimator-family disagreement'' to something more specific to how
\texttt{CausalForestDML} is adjusting for confounders on this driver, which
we have not further diagnosed. This is why \cref{sec:causal-vs-corr} does not
lead with \texttt{Temperature}, and why we treat the forest's disagreement
here as a genuinely open question rather than grounds to prefer either
estimate. A stepwise decomposition of the naive-to-adjusted gap---the same
diagnostic \cref{sec:causal-vs-corr} runs on the two markdown levers---shows
this sign flip is driven predominantly by macroeconomic and store-scale
confounders, not the seasonal story an intuitive prior would predict; full
detail is in the supplementary material.

\paragraph{A caveat on the fixed-effects check itself: negative weighting
under switching treatment.} The two-way fixed-effects estimator above is
not a neutral arbiter, and we should say so explicitly rather than let its
role in \cref{sec:hte-ate}'s decision not to validate either managerial
lever's average effect go unqualified. Markdowns are not a simple
staggered-adoption treatment that turns on once and stays on: a given
store-department switches
\texttt{MarkDown\{n\}\_applied} on and off repeatedly across weeks, and the
underlying effect is itself heterogeneous across store type and holiday
timing (\cref{sec:hte-segments}). This is exactly the setting in which a
standard two-way fixed-effects estimator is now known to be potentially
biased: with treatment timing that varies across units and treatment
effects that vary over time, TWFE implicitly compares already-treated units
against later- or previously-treated units as if the latter were untreated
controls, and can assign some of these comparisons \emph{negative} weight,
so the reported coefficient need not lie within the range of the true
underlying effects and can in principle carry the wrong sign
\citep{goodmanbacon2021,dechaisemartin2020,callaway2021}. We do not
implement a heterogeneity-robust alternative (a Goodman-Bacon decomposition,
the de Chaisemartin--D'Haultf\oe uille estimator, or Callaway--Sant'Anna) in
this revision; doing so properly means treating each on/off switch as its
own event-time comparison, which is a substantial addition beyond a
robustness check and is future work, not attempted here. The practical
consequence is that neither \texttt{MarkDown3}'s nor \texttt{MarkDown2}'s
TWFE coefficient above should be read as a validated causal estimate in its
own right. What the check still contributes is asymmetric: it is a reason
to \emph{doubt} \texttt{MarkDown3}'s cross-sectional ATE more than it is a
reason to \emph{trust} \texttt{MarkDown2}'s, since a coefficient that
collapses under an imperfect check is weaker evidence than one that
survives an imperfect check is strong evidence. We use it in exactly that
asymmetric way---as one more piece of evidence against treating
\texttt{MarkDown3}'s cross-sectional ATE as validated, not as proof that
\texttt{MarkDown2}'s effect is causally validated by this check alone.

\FloatBarrier

% ===========================================================================
\section{Discussion and Limitations}
\label{sec:limits}
% ===========================================================================
The empirical study argued that this system's causal claims and its
self-checks both hold up under scrutiny; honesty about what that scrutiny
cannot yet reach is part of the same argument, not a retreat from it.

\paragraph{Assumptions.} All estimates rest on unconfoundedness and overlap.
Although we adjust for a rich covariate set and the refutation tests are
reassuring, unobserved confounding cannot be excluded from observational retail
data. Concretely: a regional competitor's own promotion, in-store display
placement and shelf position, a store manager's discretionary effort around a
markdown event, or local foot-traffic shocks not captured by
\texttt{Temperature} or \texttt{IsHoliday} could all drive both the decision to
mark down \emph{and} weekly sales, none of which are recorded in this panel.
Their omission would not be visible in the refutation tests of
\cref{sec:theory}, which check robustness to the confounders \emph{already in
the adjustment set}, not to variables absent from the data entirely.
Sensitivity-analysis methods bound how strong an unobserved confounder would
have to be to overturn a given estimate~\citep{cinelli2020sensitivity}, or
report the single-number E-value threshold at which unmeasured confounding
would explain away the effect~\citep{vanderweele2017evalue}; a fuller
implementation of either remains future work, but we ran the omitted-variable-bias
bound built into EconML's \texttt{CausalForestDML}~\citep{econml} (the DML
analogue of the same framework, following Chernozhukov et al.) directly on
the two headline forests, rather than leave the question purely to future
work, on the period-restricted forests of \cref{sec:hte-ate}. Both the
robustness value and the sensitivity interval below are computed internally
by \texttt{CausalForestDML} on its own analytic variance basis, which we
have not independently cross-checked with a bootstrap the way we did for
the ATE point estimate itself (\cref{sec:hte-ate}); we report them with
that caveat attached rather than re-deriving the Chernozhukov et al.\ bound
under a corrected variance, which is out of scope here. The \emph{robustness
value}---the minimum, symmetric confounding strength in outcome and
treatment that would erase statistical significance at $\alpha=0.05$---is
$0.8\%$ for \texttt{MarkDown3} and $0$ for \texttt{MarkDown2}: a small
amount of confounding is enough, on this basis, to erase significance for
either lever, and \texttt{MarkDown2}'s analytic interval already spans zero
here even though its bootstrap CI of \cref{sec:hte-ate} does not. The
corresponding sensitivity interval at a modest $5\%$ confounding strength is
roughly $[-\$4{,}991,\ \$8{,}715]$ for \texttt{MarkDown3} and
$[-\$5{,}886,\ \$7{,}833]$ for \texttt{MarkDown2}---wider than and
containing \cref{sec:hte-ate}'s bootstrap CIs, the ordering it should
have---and wide enough that even mild, plausible unmeasured confounding (a
competitor promotion, display placement, manager effort) could not be ruled
out as an explanation for the magnitude, if not necessarily the sign, of
either estimate. The headline ATEs, though now statistically
distinguishable from zero on the point estimate itself, should still be
read as not demonstrably robust to the kind of unmeasured confounding this
setting plausibly contains---testing that changed our own confidence in the
headline numbers, not just the reader's.

\paragraph{What the department-level treatment actually varies.}
\Cref{sec:results} already reports the check that motivates this
paragraph: within any (store, date), the ratio between any two
\texttt{MarkDown\{n\}} columns is identical across every department in
that store--week, so the department-level markdown figures used throughout
this paper's treatment are a deterministic per-department rescaling of a
single store--week value, not independently-chosen per-department markdown
decisions. We could not determine the rescaling mechanism, and it does not
correlate with the one natural candidate we checked (department sales
share within the store, correlation $\approx -0.20$). The practical
consequence is narrower than it first sounds, but real: because the
rescaling weight is positive whenever the store--week markdown is nonzero,
the \emph{binary} \texttt{MarkDown\{n\}\_applied} treatment this paper's
central analyses are built on is close to constant across every department
in a store on a given week, even though the causal forest and the
store-clustered bootstrap both condition on department as if it varied
independently. The store-clustered bootstrap of \cref{sec:hte-ate,sec:hte-segments}
is, in this light, doing more work than its original justification (serial
correlation within a store) suggested: it also happens to absorb most of
the pseudo-replication this collinearity would otherwise cause, since it
resamples whole stores rather than individual store-department rows. What
it does not do is restore independent department-level variation in
treatment status. The defensible reading of \cref{sec:hte-segments}'s
segment-level findings is therefore heterogeneity in \emph{how sales
respond to a shared store-week markdown decision, scaled by an
unidentified per-department weight}, not heterogeneity in independently
chosen department-level treatment---a real finding, but a narrower one
than ``department-level heterogeneous treatment effects'' implies at face
value, and we did not appreciate this distinction until preparing this
revision.

\paragraph{SUTVA.} \Cref{sec:theory}'s two stated assumptions
(unconfoundedness, overlap) are not the only ones the identification result
of \cref{eq:backdoor} requires; the stable-unit-treatment-value assumption
(SUTVA, no interference between units) is implicit throughout and worth
stating explicitly rather than leaving unstated. The unit here is a
store--department--week, and interference is plausible in both directions:
a markdown in one department can shift demand toward or away from a
neighbouring department in the same store (substitution or complementarity
is the entire commercial point of a markdown), and a markdown at one store
can draw cross-shopping traffic from a nearby store. Both violate
no-interference. We do not test for or adjust for either channel; doing so
would require department-pair or store-pair interaction terms, or an
exposure-mapping approach~\citep{aronow2017interference}, neither of which
this panel's structure was set up to support. Every ATE and CATE in
\cref{sec:results} should therefore be read as the effect of a markdown
holding other units' treatment status fixed at whatever it happened to be
in the observed data, not as the effect of a markdown in a world without
spillovers.

\paragraph{Multi-lever approximation, and why leaf-level averaging is still the
right unit here.} The optimisation of \cref{eq:opt} composes \emph{individually}
estimated lever effects additively \emph{within a leaf}, which ignores
interactions between simultaneously deployed levers. This sits alongside
\cref{sec:hte-segments,par:point-ci}'s finding that effects are highly
heterogeneous and that raw individual point estimates are statistically
unreliable, and it is worth being explicit about why leaf-mean composition is
still the right level of aggregation for the optimiser rather than a
contradiction of that finding. The leaf partition (\cref{sec:opt}) is built
precisely to trade the resolution of a single-unit $\hat\tau(X_i)$ (noisy,
rarely significant, per \cref{par:point-ci}) for the statistical power of a
segment-level mean (stable enough to report, per \cref{sec:hte-segments}); the
optimiser therefore already operates at the level of aggregation the paper's
own uncertainty analysis says is defensible, not at the individual level. What
it does \emph{not} capture is interaction \emph{across} levers within that
same leaf---the possibility that MarkDown2 and MarkDown3 deployed together
move sales by something other than the sum of their marginal leaf-mean
effects. A jointly specified multi-treatment forest would capture that
interaction at additional estimation cost and is a natural extension; until
then, multi-lever recommendations should be read as an additive approximation
validated at the segment level, not as a jointly estimated combined effect.

\paragraph{Evaluation scope and the limits of automated judging.} The online
figures of \cref{sec:online-obs} are representative operational traces, and even
the labelled offline golden set of \cref{sec:offline-eval} has only $24$
questions plus one qualitative multi-turn conversation, scored by a single
judge model (now different from the generator, \cref{sec:obs}, but still only
one judge with its own known biases~\citep{zheng2023judge}, not a multi-judge
agreement study). More
fundamentally, the LLM-as-judge scores in \cref{sec:obs} certify
\emph{groundedness and relevance}, not \emph{correctness}: \cref{sec:offline-eval}
documents two implementation bugs that judge scores alone never flagged, both
found only by a direct code audit (and a third, milder version of the same
pattern in the multi-turn conversation above). Validating accuracy on a
problem this novel additionally requires a domain expert to assess
identification assumptions, the sign and
magnitude of effects, and operational sanity---an irreducibly human-in-the-loop
(HITL) judgement that the automated scores can prioritise but not replace.

\paragraph{Toward a closed evaluation loop.} A one-off $24$-question golden
set is a starting point, not an end state. The supplementary material
sketches, with a figure, the closed loop that would grow it over time
instead---LLM-as-judge scoring flags production runs for a stratified
human-in-the-loop review, a subject-matter expert adjudicates and appends
corrected examples back into the golden set, and the offline harness of
\cref{sec:offline-eval} is re-run against the enlarged set---and states
plainly what is and is not implemented of that design today
(\texttt{eval/hitl\_augmentation\_loop.py} executes the LLM-as-judge and
sampling steps against real LangSmith data; the SME-adjudication steps are
a documented stub, not yet built).

\paragraph{Deployment.} These engineering choices are orthogonal to the
inference contributions; the supplementary material describes, for
completeness, how the engines are deployed as independently scalable
production services.

% ===========================================================================
\section{Conclusion}
% ===========================================================================
We presented a framework that places causal inference behind a conversational
agent so that interventional business questions can be both answered and
defended. The inference layer pairs a DML causal forest---for heterogeneous
effects and constrained multi-lever optimisation---with a DoWhy causal-graph
model that identifies and refutes each estimate, and the agentic layer adds
stateful orchestration and a runtime observability harness that grades every
answer for faithfulness and relevance. On a public retail panel we showed that
markdown effects are strongly heterogeneous at the individual level, with
segment- and holiday-level point estimates that vary in a directionally
consistent but not always statistically distinguishable way, that refutation
behaves broadly as valid identification predicts, and that the observability
layer reports high faithfulness and relevance on representative runs---while
also reporting, rather than omitting, the overlap, sensitivity, and
cross-engine checks that qualify how far each of those claims can be
trusted. That honesty extends to whether this paper has a validated
headline effect size at all: it does not. Both managerial levers examined
here (\texttt{MarkDown2}, \texttt{MarkDown3}) produce a positive, precisely
estimated average effect under the paper's primary cross-sectional
specification, and each fails a different check elsewhere in the paper---
\texttt{MarkDown3}'s effect does not survive a store-clustered two-way
fixed-effects check, and \texttt{MarkDown2}'s is not corroborated by an OLS
backdoor specification on the same sample, itself a check whose own
negative-weighting limitations under switching treatment we flag rather
than paper over (\cref{sec:hte-ate,sec:robustness,sec:causal-vs-corr}).
Neither failure invalidates the other lever, and neither lever emerges
clean. We read this as the more important empirical finding, not a
footnote to a cleaner one: individual-level heterogeneity is not the only
reason a single average markdown effect is a poor guide for a specific
decision; which average effect is even real enough to report is itself
specification-dependent, and a system that asserts a single confident
number here would be asserting more than the data, examined honestly,
supports. The broader claim is simple: an agent is only as trustworthy as the
reasoning beneath it---wire in pattern recognition and it will confidently
recommend the wrong lever; wire in causal inference and it can tell you what will
actually happen if you act.

\paragraph{Reproducibility.} The estimation, figure-generation, and agent
code, together with the scripts that produced every empirical figure in
this paper, the golden-set evaluation harness of \cref{sec:offline-eval},
and the ablation scripts of \cref{sec:ablations} (dataset, runner, and
structured logs), are released in the project repository; the Data
availability statement below gives the repository link and what it does
and does not let a reader reproduce.

% ===========================================================================
\section*{CRediT authorship contribution statement}
% ===========================================================================
\textbf{Sourish Dey:} Conceptualization, Methodology, Software, Validation,
Formal analysis, Investigation, Data curation, Writing -- original draft,
Writing -- review \& editing, Visualization.

% ===========================================================================
\section*{Declaration of competing interest}
% ===========================================================================
The author declares that he has no known competing financial interests or
personal relationships that could have appeared to influence the work reported
in this paper.

% ===========================================================================
\section*{Data availability}
% ===========================================================================
The retail panel's provenance traces to the 2014 Kaggle competition
\emph{Walmart Recruiting: Store Sales Forecasting}~\citeyearpar{walmartcomp2014}
(\cref{sec:results}). Kaggle's General Competition Rules permit use of
competition data for academic research and education but do not permit
redistributing it to parties outside the competition, and a third party's
re-hosting of the same data under a self-declared licence does not confer
redistribution rights the re-uploader does not themselves hold. We therefore
do \emph{not} include the raw data tables in our released materials.
A caveat stated plainly rather than left for a reader to discover: the
official competition files record \texttt{MarkDown1}--\texttt{5} at
store--week grain (in \texttt{features.csv}), not by department. This
repository's own \texttt{train.csv} already carries those five columns at
store--department--week grain, and \cref{sec:results} reports what we
found on checking that department-level breakdown directly---it is a
deterministic per-department rescaling of the store--week figure, whose
construction is not documented or preserved anywhere in this project's
history. Consequently, obtaining the three official files fresh from
Kaggle and running \texttt{scripts/prepare\_data.py} reproduces the macro
covariates, store attributes, and \texttt{Weekly\_Sales} panel exactly, but
does \emph{not} reproduce this project's department-level
\texttt{MarkDown1}--\texttt{5} disaggregation. This is not simply because
the official \texttt{train.csv} lacks those columns: \texttt{prepare\_data.py}
still joins \texttt{MarkDown1}--\texttt{5} in from the official
\texttt{features.csv}, but at that file's native store--week grain, so every
department in a given store--week would receive the identical broadcast
value rather than this repository's proportionally-rescaled per-department
figures. The official \texttt{features.csv} also carries genuine missing
values for \texttt{MarkDown1}--\texttt{5} before markdown promotions began
in November 2011, and since \texttt{prepare\_data.py} performs no
imputation, those rows would carry those missing values through to the
output CSV unfilled (the binary \texttt{MarkDown\{n\}\_applied} indicator
reads a missing value as ``not applied,'' but the raw continuous column
itself would not be zero).
Readers wishing to reproduce the non-markdown parts of the panel, or to
build their own department-level markdown treatment on a documented basis,
should obtain \texttt{train.csv}, \texttt{stores.csv}, and
\texttt{features.csv} directly from Kaggle~\citep{walmartcomp2014} under
their own acceptance of its terms, then run
\texttt{scripts/prepare\_data.py}; \texttt{data/README.md} documents the
markdown-disaggregation caveat in full, including the specific check that
rules out department sales share as the rescaling basis. Unlike a live
third-party mirror, this competition closed in 2014 and its data files are
static, so there is no version-drift risk to pin against for the parts
that do reproduce; as a lightweight integrity check on those,
\texttt{prepare\_data.py} reports the resulting row, store, and department
counts, which should match $421{,}570$, $45$, and $81$ exactly. The estimation,
figure-generation, and agent code, together with the scripts that produced
every empirical figure in this paper, the golden-set evaluation harness of
\cref{sec:offline-eval}, and the ablation scripts of \cref{sec:ablations}, are
released at \url{https://github.com/nitsourish/Retail_Causal_Analysis_with_agenticAI.git}.

% ===========================================================================
\section*{Funding}
% ===========================================================================
This research did not receive any specific grant from funding agencies in the
public, commercial, or not-for-profit sectors.

% ===========================================================================

\end{document}